\documentclass[10pt]{article}
\usepackage[preprint]{tmlr}
\renewcommand{\headrulewidth}{0pt}

\makeatletter
\input{t1lmr.fd}
\makeatother
\DeclareFontShape{T1}{lmr}{bx}{sc}{<->ssub*cmr/bx/sc}{}
\DeclareFontShape{T1}{lmr}{b}{sc}{<->ssub*cmr/bx/sc}{}

\usepackage{amsmath,amsfonts,bm}

\def\eqref#1{equation~\ref{#1}}

\def\1{\bm{1}}

\DeclareMathAlphabet{\mathsfit}{\encodingdefault}{\sfdefault}{m}{sl}
\SetMathAlphabet{\mathsfit}{bold}{\encodingdefault}{\sfdefault}{bx}{n}

\usepackage{xcolor}
\usepackage{hyperref}
\hypersetup{
  colorlinks=true,
  citecolor=blue!60!black,
  linkcolor=blue!60!black,
  urlcolor=blue!60!black
}
\usepackage{url}
\usepackage{amsmath}
\usepackage{subcaption}
\usepackage{graphicx}
\usepackage{booktabs}
\usepackage{array}
\usepackage{multirow}
\usepackage{etoolbox}
\usepackage{siunitx}
\usepackage{makecell}
\robustify\bfseries
\newcolumntype{C}[1]{>{\centering\arraybackslash}p{#1}}

\title{Mind the Gap: Isolating, Assessing and Improving Cross-Variate In-Context Learning for Multivariate Time-Series Foundation Models}

\author{\name Xiaokun Zhu\thanks{Work done while at Toyota Motor Europe.} \email xiaokun.zhu@kuleuven.be \\
      \addr Department of Electrical Engineering (ESAT)\\
      KU Leuven
      \AND
      \name Felix Loth \email felix.loth@toyota-racing.com \\
      \addr Toyota Racing
      \AND
      \name Jens U. Brandt \email jens\_uwe.brandt@th-koeln.de \\
      \addr TH Köln
      \AND
      \name Noah C. Pütz \email noah\_christoph.puetz@th-koeln.de \\
      \addr TH Köln
      \AND
      \name Marc Hilbert \email marc.hilbert@toyota-racing.com \\
      \addr Toyota Racing
      \AND
      \name Fabien Despinoy \email fabien.despinoy@toyota-europe.com \\
      \addr Toyota Motor Europe
      \AND
      \name Rahaf Aljundi \email rahaf.al.jundi@toyota-europe.com \\
      \addr Toyota Motor Europe
      }

\def\month{MM}
\def\year{YYYY}
\def\openreview{\url{https://openreview.net/forum?id=XXXX}}

\begin{document}

\maketitle

\begin{abstract}
Multivariate Time-Series Foundation Models (TSFMs) are credited with cross-variate In-Context Learning (ICL), yet forecasting benchmarks cannot isolate it: they score within-variate extrapolation (a model's ``X-mind'') and cross-variate ICL (its ``Y-mind'') jointly, so neither success nor failure can be clearly attributed. We bridge this evaluation gap with the \emph{Noise Test}, which silences the X-mind by construction, and \emph{Nowcasting}, a practical task that carries the question to real data through disjoint contexts. Applied to five multivariate TSFMs, they expose a capability gap: Y-mind skill varies by two orders of magnitude across models, and no model is robust, with largely shared shortfalls in brittleness to distribution shift and lags, and easy preemption by the X-mind. A simple NaN-delimiter strategy makes Nowcasting accessible without retraining, but its gains stay bounded by these limitations. We trace them to a methodological gap, training pairs cut adjacently from a single recording, and show that continued pre-training of Chronos-2 on synthetic data improves it on all four Nowcasting test cases, by 7--40\% in relMAE, at almost no cost to its forecasting performance.

\end{abstract}

\section{Introduction}
\label{sec:intro}

\begin{figure}[t]
  \centering
  \includegraphics[width=\textwidth]{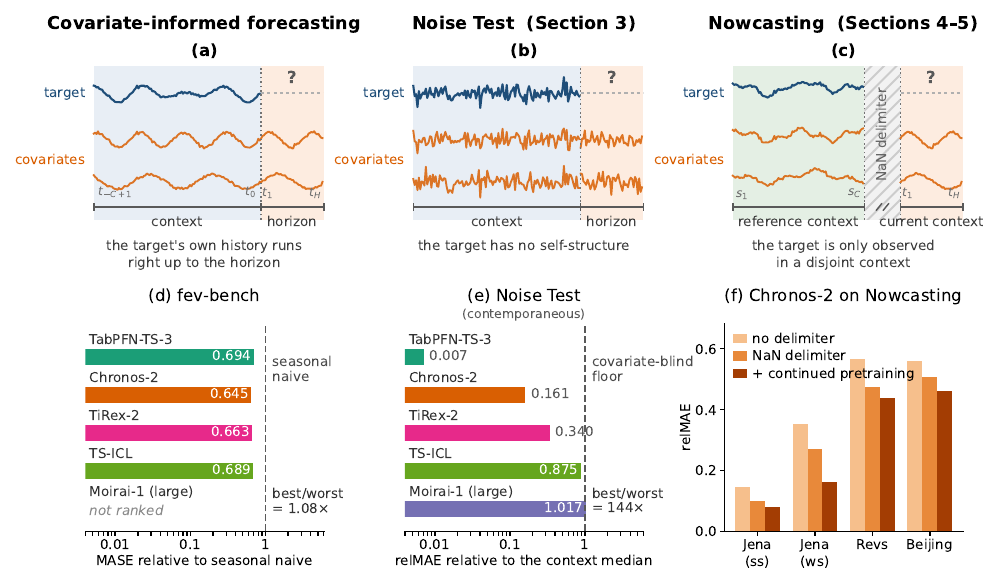}
\caption{\textbf{Three ways to test a multivariate TSFM about its cross-variate ICL.} \textbf{(a)} Covariate-informed forecasting conflates within-variate skill (``X-mind'') and cross-variate skill (``Y-mind''), leaving the models within $1.08\times$ of one another on fev-bench \citep{fevbench_leaderboard} in (d); \textbf{(b)} our Noise Test (\autoref{sec:noise-setup}) silences the X-mind with i.i.d.\ noise, separating the same models by $144\times$ in (e), while exposing common failure modes (\autoref{sec:noise-failure-modes}); \textbf{(c)} on the practical Nowcasting task (\autoref{sec:nowcasting-def}), which also demands the Y-mind and the suppressiion of the X-mind: a NaN delimiter (\autoref{sec:nowcasting-delimiter}) unlocks it in models never trained for it, and continued pre-training on synthetic Nowcasting instances improves it further (\autoref{sec:training}), in (f).}
  \label{fig:overview}
\end{figure}

Inspired by the strong zero-shot performance of language and multimodal foundation models~\citep{brown_language_2020, radford2021clip}, time-series foundation models (TSFMs) leverage Transformer architectures and large-scale pre-training with the promise of enabling predictions on unseen time series~\citep{aksu2024giftevalbenchmarkgeneraltime}. One emerging capability of foundation models, in-context learning (ICL)~\citep{brown_language_2020}, is arguably critical for multi-variate time series, due to the lack of shared semantics across time series of various domains. Most first-generation TSFMs, such as TimesFM~\citep{timesfm}, Lag-Llama~\citep{rasul2024lagllama} and Chronos~\citep{ansari2024chronos}, support only univariate time series and treat multivariate series as a set of channel-independent problems. Such models are in principle unable to capture the cross-variate dependencies that pervade real-world multivariate data (e.g., temperature, humidity and air density jointly determining atmospheric pressure in weather records; promotions and price driving demand in retail). Recent models, such as Chronos-2~\citep{ansari2025chronos2} and TS-ICL~\citep{naour2026tsicl}, aim to close this gap, both architecturally through cross-variate attention mechanisms and with a training recipe that involves covariate-informed forecasting (\autoref{sec:related-tsfms} surveys this space). The reported performance gains, obtained when covariates known over \emph{both} the context and the horizon are supplied, are presented as evidence that these models have acquired a degree of cross-variate in-context learning (ICL).

While these results indicate the existence of some cross-variate ICL, they say little about the natural follow-up questions: How strong is it? Does it differ across models? What are its limitations? The core issue is that, for TSFMs, cross-variate ICL is rarely isolated and evaluated \emph{on its own} (see~\autoref{sec:related-probes} for the closest attempts to our knowledge). Models are benchmarked on multivariate forecasting tasks, which entangle two capabilities and score them \emph{jointly}: (1) within-variate forecasting, which exploits trend, seasonality, and other within-variate structure; and (2) the ICL of cross-variate relationships. For brevity, in this paper, we refer to the former as the model's ``\textbf{X-mind}'' and the latter as its ``\textbf{Y-mind}''\footnote{Loosely, the names are directional: laying out a multivariate series as a grid with time on the $x$-axis and variates on the $y$-axis, the X-mind operates along $x$ (within-variate) while the Y-mind operates along $y$ (cross-variate).}. In these terms, for example, the recent fev-bench, a suite of ``100 forecasting tasks across seven domains, including 46 with covariates''~\citep{shchur2026fevbenchrealisticbenchmarktime}, tells us only that Chronos-2's X-mind and Y-mind \emph{combined} outperform TabPFN-TS-3's; it says little about the relative strength and limitations of the two models' Y-mind \textit{per se}.

To close this gap, we propose two complementary evaluative instruments: (1) the \emph{Noise Test} (Figure~\ref{fig:overview}(b)), a synthetic evaluation protocol that silences the X-mind with stationary noise and thereby evaluates the model's Y-mind free of the X-mind's confound; (2) \emph{Nowcasting} (Figure~\ref{fig:overview}(c)), a practical task on real data in which the target channel is only observed in a \textit{disjoint} context. We apply these two instruments to five multivariate TSFMs: Chronos-2~\citep{ansari2025chronos2}, TS-ICL~\citep{naour2026tsicl}, TabPFN-TS-3~\citep{hoo2026from}, and TiRex-2~\citep{podest2026tirex2generalizingtirexmultivariate}, four recent models that emphasize cross-variate ICL, together with Moirai-1~\citep{woo2024moirai}, the first mainstream TSFM to offer native multivariate support.

The Noise Test (\autoref{sec:noise-test}) tells apart models that joint benchmarks cannot: the same models that lie within $1.08\times$ of one another on fev-bench, which scores the X-mind and the Y-mind jointly, differ by up to $144\times$ on the Noise Test (\autoref{fig:overview}(d--e)). Furthermore, the test exposes common failure modes: the models are fragile to distribution shift, lagged relations, and X-mind preemption. For Nowcasting (\autoref{sec:nowcasting}), which also demands the Y-mind but no TSFMs are specifically trained for, we propose the NaN-delimiter strategy, which requires no retraining and no architectural change. It lowers Chronos-2's relMAE on all four test cases, by 10--32\%, and likewise helps every other model the Noise Test credits with a capable Y-mind. The evaluation results of Nowcasting agree with the Noise Test, and the failure modes the latter exposed resurface in the former. Going beyond evaluation, we show how Chronos-2's nowcasting performance can be further improved with synthetic-data-based continued pretraining (\autoref{sec:training}), which lowers relMAE by a further 7--40\% on all four test cases (Figure~\ref{fig:overview}(f)). This suggests that Nowcasting is not merely a task to be solved but also a diet that exercises the Y-mind, one that full-scale pre-training may benefit from.

Our contributions are:

\begin{itemize}
    \item \textbf{The \textit{Noise Test}}: the first evaluation protocol that isolates cross-variate ICL (\autoref{sec:noise-test});
    \item \textbf{\textit{Nowcasting}}: a practical task, to which we show, for the first time, how TSFMs can be applied (\autoref{sec:nowcasting}), and how training on it strengthens cross-variate ICL (\autoref{sec:training}).
\end{itemize}

\section{Related Work}
\label{sec:related_work}

\subsection{Multivariate TSFMs}
\label{sec:related-tsfms}

The recent advancement of Multivariate TSFMs is accompanied by an emphasis on cross-variate ICL and covariate-informed tasks. This emphasis has a direct architectural consequence: to condition on covariates whose values are known over the horizon, a model must let a covariate's value at a predicted step reach the position that predicts it. Encoder-style designs provide this natively, while designs that are causal in time need an explicit remedy. Chronos-2~\citep{ansari2025chronos2} is a patch-based encoder-only transformer that alternates attention along the time and group (variate) axes and emits multi-step quantile forecasts in a single pass. TS-ICL~\citep{naour2026tsicl} is a time-indexed encoder--regressor whose queries are addressed by continuous time coordinates, which additionally makes imputation native\footnote{TS-ICL natively exposes \emph{two} inference interfaces (forecast and impute). We evaluate both in this paper.}. TiRex-2~\citep{podest2026tirex2generalizingtirexmultivariate}, though built on recurrent xLSTM blocks with a causal target stream, encodes future-known covariates through separate \emph{bidirectional} branches. TabPFN-TS-3~\citep{hoo2026from} is adapted from the tabular foundation model TabPFN~\citep{hollmann2023tabpfntransformersolvessmall}: forecasting becomes set-based regression of the target on engineered, largely time-derived features, with no native sequential axis at all\footnote{This makes it uniquely convenient for our study: its X-mind can be shut off by simply withholding the time-derived features.}.

Toto~2.0~\citep{khwaja2026toto20timeseries} is the notable outlier: it is natively multivariate but strictly causal in time, with no remedy of the kind TiRex-2 has. Its multivariate capability serves the \emph{joint forecasting} of correlated channels, not the conditioning of a target on designated covariates. We therefore exclude Toto~2.0 from the main evaluation, which it cannot tackle in principle, and only include it where causality poses no obstacle (\autoref{sec:noise-failure-modes}).

\subsection{Evaluating Cross-Variate ICL}
\label{sec:related-probes}

As discussed in \autoref{sec:intro}, benchmarks such as fev-bench \citep{shchur2026fevbenchrealisticbenchmarktime} assess the X-mind and Y-mind jointly and are therefore uninformative about the Y-mind on its own. Two recent works probe deeper, but the distinction between the two minds remains absent, and both works are limited as a result.

\citet{ghoroghchian2026} attach a leading covariate to both real-world and noise targets, and report that Chronos-2, Moirai, and Toto largely ignore it. Their isolation of the Y-mind is, however, incidental and narrow: (i) this leading covariate is the only cross-channel relationship they examine; and more importantly (ii) they never recognize noise as the instrument that suppresses the X-mind and thereby isolates the Y-mind, so that when Chronos-2 fails to exploit the leading covariate on real data even at offsets as small as 14--16 steps, they read this as a fundamental incapacity, overlooking that \emph{the very same} offsets, tested on noise targets where the X-mind is silenced, would have elicited the capability they declare absent (\autoref{sec:noise-failure-modes}). Their conjecture that pre-training leaves models ``defaulting to univariate overreliance'' is close to ours (\autoref{sec:training}); our Noise Test and the X-mind preemption sweep (\autoref{sec:noise-failure-modes}) put it to a proper test.

\citet{berthelier2026} instead probe the covariate usage of Chronos-2 and TabPFN-TS-3 through controlled algebraic target--covariate relations, but still evaluate via covariate-informed forecasting: the target's own history remains in the context, and the covariates are drawn from structured (autocorrelated) generators, so the target stays self-predictable and the X-mind's contribution is never cleanly removed. This inability to suppress the X-mind carries a hidden cost: it cannot reliably surface a weak Y-mind, as the same group's own subsequent model, TS-ICL \citep{naour2026tsicl}, reveals under our evaluation protocol (\autoref{sec:noise-contemporaneous}).

\subsection{Univariate ICL with Disjoint Contexts}

\citet{faw2025incontext} adapt TimesFM~\citep{timesfm}, a \emph{univariate} TSFM, to condition on multiple related series presented jointly in its context window. Their ICL is \emph{univariate} and involves no cross-variate relation, which makes our scope complementary to theirs. Moreover, they handle disjoint contexts through two measures: a learnable separator token and retraining the base model \emph{without} positional encodings (NoPE). Whether either measure is necessary for \emph{cross-variate} ICL over \emph{disjoint} contexts remains open. Our results (\autoref{sec:nowcasting}) show that the second is not, and the first can be supplied by a block of NaNs (\autoref{sec:nowcasting-delimiter}).

\subsection{Theoretical Capability of Multivariate Architectures}

\citet{wu2026understanding} give a theoretical account of Moirai-1's design: they prove by construction that a transformer equipped with its any-variate attention can implement in-context least-squares regression for autoregressive models with an arbitrary number of covariates, and complement this with a pretraining generalization bound for data satisfying Dobrushin's condition. In our terms, this establishes that Moirai-1's architecture can, in principle, possess a Y-mind. It says little, however, about the released open-weights Moirai-1: their construction is existential, and their learning bound presumes a data regularity that the actual pretraining corpus need not satisfy. In our evaluation, Moirai-1 shows no sign of a Y-mind (\autoref{sec:noise-contemporaneous}).

\section{The Noise Test}
\label{sec:noise-test}

To evaluate a multivariate TSFM's Y-mind (cross-variate ICL) on its own, rather than confounding it with the model's X-mind (within-variate extrapolation) as current benchmarks do, we construct \textbf{a special case of covariate-informed forecasting} that meets two conditions (N1 \& N2).

\textbf{(N1) The X-mind is inert.} The target's observed values over the context carry no exploitable temporal structure, and the target stays stationary across context and horizon, so the X-mind can neither help nor hurt beyond a known minimum: the best within-variate strategy is a constant forecast of an appropriate context statistic (e.g., the context median), a floor that leaves the Y-mind essentially all of the work.

\textbf{(N2) The Y-mind is sufficient.} The target's horizon values are fully determined by the covariates, so a perfect Y-mind can pick up this relationship from the context and attain zero error.

\subsection{Setup and notation}
\label{sec:noise-setup}

Both \textbf{N1 \& N2} can be met by introducing within-variate noise and cross-variate determinism in covariate-informed forecasting. We term the resulting task the \emph{Noise Test} and provide a formal definition next.

A covariate-informed forecasting task presents a model with $K+1$ time-aligned channels (a \emph{target} $z$ and \emph{covariates} $c^{(1)}, \dots, c^{(K)}$) over $C+H$ timesteps ($t_{-C+1}, \dots, t_0, \dots, t_{H}$). The target is observed only up to the timestep $t_0$; the covariates are known over the entire span. Given this input, the model $f_\theta$ produces a prediction over the target's horizon values,

\begin{equation}
\label{equ:cif}
  f_\theta \;:\; \Big( z_{-C+1:0},\; c^{(1)}_{-C+1:H}, \dots, c^{(K)}_{-C+1:H} \Big)
  \;\longmapsto\;
  \hat{z}_{1:H},
\end{equation}
where $x_{a:b}$ denotes a channel's values at timesteps $t_a$ through $t_b$, and the prediction $\hat{z}_{1:H}$ is either a point forecast or a predictive distribution. All models we evaluate support covariate-informed forecasting natively, and the Noise Test requires nothing beyond it.

\paragraph{Data generation.} (i) Each covariate $c^{(k)}$ is an independent sequence of i.i.d.\ Gaussian noise over the full span, min-max normalized to $[0,1]$; (ii) The target is a fixed map ($g$) of current or lagged covariate values,

\begin{equation}
\label{equ:relation}
  z_t \;=\; g\big( c^{(k_1)}_{t-\delta_1}, \dots, c^{(k_m)}_{t-\delta_m} \big)
  \qquad \text{for every } t,
\end{equation}

where the source subset $\{k_1,\dots,k_m\} \subseteq \{1,\dots,K\}$, the lags $\delta_j \ge 0$, and the map $g$ is drawn from a library $\mathcal{G}$ of linear and nonlinear transform families with randomized parameters (see \autoref{app:transforms} for details).

Under such a setting, the target inherits the covariates' statistics: it is itself stationary noise, offering the X-mind no temporal structure to exploit and no distributional seam between context and horizon to stumble over (meeting \textbf{N1}). Yet the task is perfectly solvable by the Y-mind (meeting \textbf{N2}): the context is, in effect, a supervised training set of (covariates $\rightarrow$ target) examples, with the horizon as its held-out test set.

\paragraph{Metric.} We report \textbf{relMAE}: the horizon MAE (Mean Absolute Error) of a model's point forecast divided by the horizon MAE of the best \emph{covariate-blind} trivial predictor, aggregated across instances by geometric mean (the natural average for ratios). Note that the seasonal-naive baseline in the denominator of the usual MASE metric~\citep{hyndman2006another} is meaningless on a target with no self-structure, we therefore \textbf{normalise instead by the optimal \textit{covariate-blind} predictor}, estimated by the context median, whose error is a floor that no amount of within-variate skill can consistently beat. \textbf{A relMAE $\approx 1$ therefore means the covariates were ignored, and relMAE $< 1$ is attributable to the Y-mind.}

\subsection{Base case: contemporaneous relations}
\label{sec:noise-contemporaneous}

\begin{figure}[t]
\centering
\begin{minipage}[c]{0.44\textwidth}
\captionsetup{type=table}
\caption{\textbf{Contemporaneous Noise Test.} Geometric mean over $100$ instances. TabPFN-TS-3 is evaluated with its time-derived features disabled, which shuts off its X-mind entirely.}
\label{tab:noise-contemporaneous}
\centering\small
\begin{tabular}{lc}
\toprule
Model (config) & relMAE\,$\downarrow$ \\
\midrule
TabPFN-TS-3 (w/o derived features) & 0.007 \\
Chronos-2 & 0.161 \\
TiRex-2 & 0.340 \\
TS-ICL (forecast) & 0.881 \\
TS-ICL (impute) & 0.875 \\
Moirai-1 (large) & 1.017 \\
\bottomrule
\end{tabular}
\end{minipage}\hfill
\begin{minipage}[c]{0.53\textwidth}
\centering
\includegraphics[width=\linewidth]{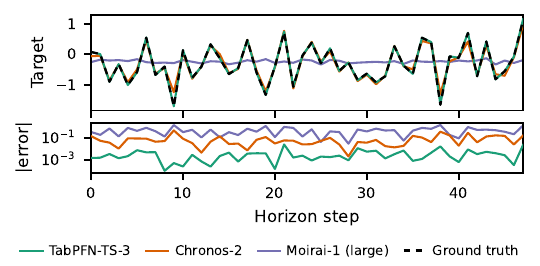}
\caption{\textbf{A typical Noise Test instance.} }
\label{fig:noise-example}
\end{minipage}
\end{figure}

We start with contemporaneous instances: all lags $\delta_j = 0$ in~\autoref{equ:relation}, context length $C = 352$, horizon length $H = 48$, and $K = 6$ covariates in~\autoref{equ:cif}. All models are subjected to the \emph{identical} 100 test instances, with the covariate noise, the source subset, and the map $g$ randomized independently per instance.

\paragraph{Results.} As \autoref{tab:noise-contemporaneous} shows, the Y-mind ranking is TabPFN-TS-3 $>$ Chronos-2 $>$ TiRex-2 $>$ TS-ICL $>$ Moirai-1, spanning about two orders of magnitude in relMAE: from near-perfect recovery of the relation to no measurable use of the covariates at all (\autoref{fig:noise-example} shows what that spread looks like on a single instance). Notably, this ranking is not recoverable from benchmarks that score the X-mind and the Y-mind jointly: e.g., fev-bench's overall scores in fact reverse TabPFN-TS-3's cross-variate advantage over every model in our study that they rank~\citep{fevbench_leaderboard}, and with the X-mind left unsuppressed, TS-ICL's weak Y-mind can go undetected \citep[cf.][Figs.~5(b) and~6]{naour2026tsicl}.

\subsection{Stress cases: distribution shift, lags, and preemption}
\label{sec:noise-failure-modes}

Our base case (\autoref{sec:noise-contemporaneous}) is deliberately minimal: relations are lag-free ($\delta_j = 0$), the covariate distribution is stationary, and the target is pure noise. Real tasks offer none of these simplifications: effects follow their causes with delay, deployment data drifts away from the context, and targets carry their own temporal structure. We therefore vary the test instances along these three axes, each restoring one real-world complication while preserving the test's controlled attribution. Common failure modes are revealed.

\begin{figure}[t]
    \centering
    \includegraphics[width=\linewidth]{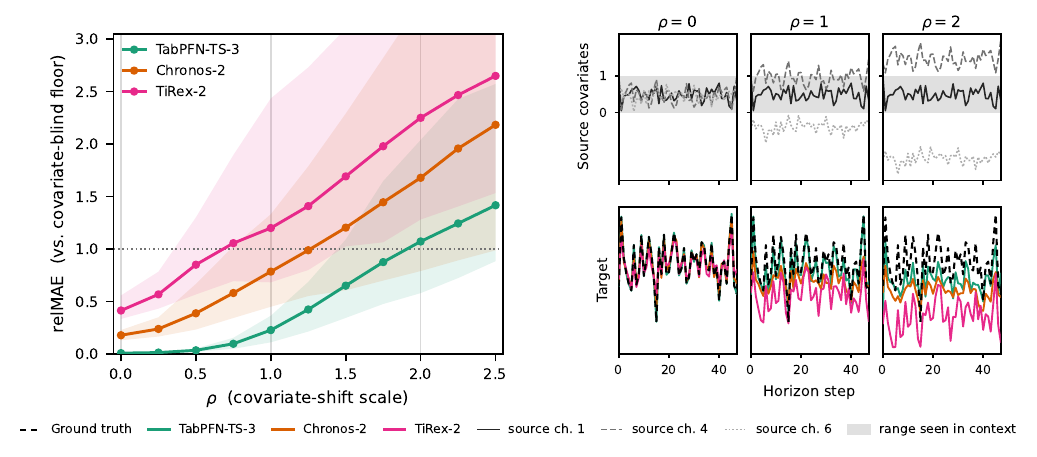}
    \caption{\textbf{All capable models are brittle under distribution shift.} \textbf{Left:} geometric-mean relMAE over the 83 of 100 instances that admit the shift construction (\autoref{app:shift-construction}), IQR shaded, against the displacement magnitude $\rho$. \textbf{Right:} a representative instance at $\rho \in \{0, 1, 2\}$. \emph{Top:} its three source covariates. \emph{Bottom:} the target, identical across all three columns by construction, together with each model's prediction.}
    \label{fig:noise-shift}
\end{figure}

\textbf{Distribution shift.} To test whether an in-context-learned relation transfers beyond the covariate region it was learned from, we push the source covariates in the horizon out of the context's support while holding the target channel fixed (to numerical precision), thus preserving the Noise Test's stationarity conditions (N1). We sweep the displacement magnitude $\rho$ from $0$ to $2.5$ (see \autoref{app:shift-construction} for construction details). The results (\autoref{fig:noise-shift}) show that all previously capable models are brittle: the learned relation does not extrapolate far beyond the context's covariate support.

\textbf{Lagged relations.}
To probe for even a minimal ability to handle lagged relations, we run a pure \emph{offset noise test}: a single leading covariate with $z_t = c^{(1)}_{t-\delta}$, i.e., the noise-based leading-covariate test of \citet{ghoroghchian2026} applied more systematically. As \autoref{tab:noise-offset} shows, \textbf{Chronos-2 and TiRex-2 \emph{do} exploit the leading covariate, but only to a limited extent} when $\delta \leq 32$, and TS-ICL (impute) shows an even narrower capability ($\delta \leq 4$), \textbf{while every other model fails at every offset, suggesting that for them the capability is missing outright rather than merely weak.} In particular, a single step of lag annihilates TabPFN-TS-3's strong cross-variate skill (even with the RunningIndex feature\footnote{Under the \emph{contemporaneous} Noise Test ($\delta_j = 0$) the time-derived features of TabPFN-TS-3 carry no meaningful signal, whereas under the \emph{lagged} Noise Test ($\delta_j > 0$) RunningIndex is the only feature that could in principle help the model.}). The brittleness is further confirmed by a lagged version of the contemporaneous Noise Test of \autoref{tab:noise-contemporaneous} (see \autoref{app:lagged-full}). Note that \citet{ghoroghchian2026} overlooked this bounded capability of Chronos-2: their noise-based leading-covariate test sits at a single lag of 48 steps, larger than the 32-step threshold we identify, while their real-world cases leave the interfering X-mind unsuppressed (a failure mode we examine next).

\begin{table}[t]
\centering
\small
\caption{\textbf{Only three models read even the simplest lagged relation, and none beyond $\delta = 32$} in the Offset Noise Test ($z_t = c^{(1)}_{t-\delta}$, white-noise leading covariate, $C = 1024$, $H = \delta$). TS-ICL's forecast mode does not accept a single-step future covariate and therefore cannot be evaluated at $\delta = 1$.}
\label{tab:noise-offset}
\begin{tabular}{@{}lccccc@{}}
\toprule
& \multicolumn{5}{c}{gmean relMAE over 100 seeds at offset $\delta$ $\downarrow$} \\
\cmidrule(lr){2-6}
Model (config) & {1} & {4} & {16} & {32} & {64} \\
\midrule
Chronos-2 & \bfseries 0.425 & \bfseries 0.161 & \bfseries 0.308 & \bfseries 0.838 & 0.998 \\
TabPFN-TS-3 (w/o derived features) & 1.013 & 1.000 & 0.999 & 1.000 & 1.001 \\
TabPFN-TS-3 (w/ RunningIndex) & 0.991 & 1.000 & 0.999 & 0.999 & 0.998 \\
TS-ICL (forecast) & {--} & 0.971 & 1.001 & 0.999 & 1.001 \\
TS-ICL (impute) & \bfseries 0.176 & \bfseries 0.641 & 1.001 & 0.999 & 0.999 \\
Moirai-1 (large) & 1.079 & 1.010 & 1.013 & 1.015 & 1.014 \\
Toto-2 (2.5b) & 1.041 & 0.997 & 0.999 & 0.998 & 0.998 \\
TiRex-2 & \bfseries 0.231 & \bfseries 0.629 & \bfseries 0.791 & \bfseries 0.885 & 0.999 \\
\bottomrule
\end{tabular}
\end{table}

\begin{figure}[ht!]
    \centering
    \includegraphics[width=\linewidth]{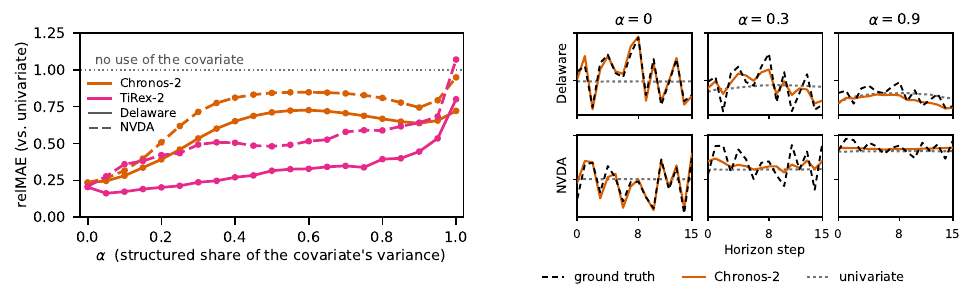}
\caption{\textbf{Both Chronos-2 and TiRex-2 lose their use of the covariate as within-variate structure grows.} Each instance is an offset noise test ($z_t = c^{(1)}_{t-\delta}$) at an offset the model demonstrably reads in \autoref{tab:noise-offset}: $\delta = 16$ for Chronos-2, and $\delta = 1$ for TiRex-2. The leading covariate mixes a fresh white-noise stream $\varepsilon$ with real structure $r$, as $\sqrt{1-\alpha}\,\varepsilon + \sqrt{\alpha}\,r$ (variance-preserving), where $r$ is a standardized window drawn at random from one of the two real-world series of \citet{ghoroghchian2026}. \textbf{Left:} relMAE against the same model's univariate forecast (geometric mean over 100 instances). \textbf{Right:} one typical instance per source over the horizon, sharing a y-scale within each row. See \autoref{app:xmind-preemption} for complete results.}
\label{fig:xmind_preemption}
\end{figure}

\textbf{X-mind preemption.} By construction, the Noise Test denies the X-mind any story to tell. In real tasks, the targets can carry trends, persistence, and seasonality. Nevertheless, a robust model should be able to resist the preemption of the X-mind when the cross-variate signal is overwhelming. To test this, we start from a task Chronos-2 and TiRex-2 demonstrably solve (the \emph{offset noise test} in \autoref{tab:noise-offset}), and gradually blend within-variate structure (sampled from real-life data) into the covariate (and hence into the target that copies it with a lag) while keeping the cross-variate relation unchanged\footnote{The horizon covariate is withheld for Chronos-2 to prevent information leakage through the covariate's own within-variate correlation. For TiRex-2 the horizon covariate is provided due to a model peculiarity: TiRex-2 loses its covariate skill across the board in the cleaner setting. See \autoref{app:xmind-preemption} for complete results, where our observations still hold.}. As shown in \autoref{fig:xmind_preemption} and \autoref{fig:xmind_appendix}, both models' use of the covariate deteriorates as within-variate structure is introduced.

\section{The Nowcasting Task}
\label{sec:nowcasting}

The Noise Test (\autoref{sec:noise-test}) is a pure evaluation device for the Y-mind. We now show that a broad and practically valuable class of real-world tasks demands the same thing: a working Y-mind, and an X-mind properly suppressed. We next define the task by contrasting it with covariate-informed forecasting.

\subsection{Task definition}
\label{sec:nowcasting-def}

Covariate-informed forecasting, as defined in~\autoref{equ:cif}, grants the model one crucial resource: the target's own observed history $z_{-C+1:0}$, immediately before the horizon. In many real settings, that resource does \textit{not} exist: e.g., the channel of interest may be costly to acquire, or need equipment unavailable at deployment. What \emph{is} available in such settings are (a) the concurrent readings of the other channels over the window of interest, and (b) recordings that \emph{do} capture the missing channel alongside the others but are \emph{disjoint} from the window of interest, in time or in source, e.g., an earlier production run, an instrumented sibling machine, or a held-out calibration session. Predicting the missing channel over the current window from these two resources is a task we term \emph{Nowcasting}, adapting the term from economics (see~\autoref{app:nowcasting-related} for its relation to other related tasks).

Formally, a Nowcasting task is specified by two pieces of data living on two \emph{separate} time axes, $\mathcal{S}$ and $\mathcal{T}$: the timesteps in $\mathcal{T}$ need not directly follow those in $\mathcal{S}$, and the two need not share a sampling grid or even a common clock. The first piece is a \emph{reference context}: all $K+1$ channels observed jointly at the $C$ timesteps $\mathcal{S} = \{s_1,\dots,s_C\}$, i.e.\ the target values $z_s$ together with the covariate values $c^{(k)}_s$. The second is the \emph{current context}: covariate values $c^{(k)}_t$ at the $H$ timesteps $\mathcal{T} = \{t_1,\dots,t_H\}$, where the target is not observed. The task is to predict the target over the current context (\autoref{fig:overview}(c)),
\begin{equation}
\label{equ:nowcast-def}
\hat{z}_{\mathcal{T}} \;=\; f\Big( \underbrace{\big(z_s, c^{(1)}_s,\dots,c^{(K)}_s\big)_{s \in \mathcal{S}}}_{\text{reference context}},\; \underbrace{\big(c^{(1)}_t,\dots,c^{(K)}_t\big)_{t \in \mathcal{T}}}_{\text{current context}} \Big).
\end{equation}

\subsection{Datasets}
\label{sec:nowcasting-data}

Nowcasting rests on one substantive assumption: the cross-variate relation shared between the reference context and the current context must be more than auxiliary. Since the target has no history on the current time line, the covariates carry the entire predictive burden, and the achievable accuracy is bounded by how strongly they determine the target. On weakly covariate-determined data, model failure and task impossibility become confounded. This rules out the convenient recipe of recycling covariate-informed tasks from benchmarks such as fev-bench~\citep{shchur2026fevbenchrealisticbenchmarktime} and making their contexts disjoint by construction: those covariates (e.g., holiday flags) are included as auxiliary boosters to sharpen a forecast built on the target's own history but rarely come close to determining the target \emph{on their own}.

We therefore hand-pick datasets with two properties: the covariates should strongly determine the target, and the relation should plausibly persist across disjoint windows. We choose three domains: (i) \textbf{Revs}~\citep{kegelman2017insights}, high-frequency racing telemetry in which vehicle dynamics couple driver inputs to vehicle states; reference and current contexts come from different recordings. (ii) \textbf{Jena}~\citep{jena_climate}, 10-minute weather-station data whose variables nearly \textit{determine} one another thermodynamically; the same-season variant (\textbf{summer$\leftrightarrow$summer}) keeps the reference and current covariate ranges aligned, while the cross-season variant (\textbf{winter$\leftrightarrow$summer}) leaves the physical relation intact but shifts the covariate distribution, mirroring the distribution-shift Noise Test in \autoref{sec:noise-failure-modes}. (iii) \textbf{Beijing}~\citep{zhang2017cautionary}, daily air-quality and meteorological measurements, with reference context possibly drawn from a \emph{different monitoring site}. Together, the cases span both flavors of disjointness (across time and across sources) and a gradient of relation stability, from near-deterministic physics to noisy telemetry.

In evaluation, we instantiate \autoref{equ:nowcast-def} with $H=64$ and $C=1200$. A 64-step window slides over each current context recording with stride 16. Within such a window, each channel\footnote{We exclude degenerate channels containing mostly zeros (brake in Revs, RAIN in Beijing) to avoid metric artifacts: the context-median baseline collapses toward zero on such a channel, making relMAE explode on even tiny absolute errors.} in turn serves as the nowcasting target: its 64 values ($z_{t_{1:64}}$) are withheld and predicted from the covariates, informed by a 1200-step\footnote{For Beijing, whose context files are shorter than 1200 (1036), the entire drawn file serves as the reference context.} disjoint reference context drawn at random from a \emph{different} recording. The draws are fixed by a shared seed, so all models are evaluated on identical instances: about 38k in total per model variant. See \autoref{app:nowcasting-datasets} for details on dataset preprocessing and test-case construction.

\subsection{Presenting Nowcasting to TSFMs: the NaN-Delimiter Strategy}
\label{sec:nowcasting-delimiter}

The task definition of Nowcasting (\autoref{equ:nowcast-def}) does not match the covariate-informed forecasting interface of TSFMs (\autoref{equ:cif}): the interface expects one contiguous series on one time line. The natural way to feed a Nowcasting task is to \emph{stitch} the reference context and the current context into history and horizon. However, everything in the model's pretraining says that the history continues into the horizon, so the X-mind's default is to extrapolate the reference's target history across the boundary, which is precisely wrong. Prior work has even declared TSFMs outright \emph{incompatible} with this kind of task~\citep{gotz2026scalablemultitaskmodelvirtual}.

However, the obstacle here is framing rather than a missing capability: a model can have a Y-mind (as shown in \autoref{sec:noise-test}), so what remains is to suppress its interfering X-mind. For TabPFN-TS-3 the X-mind can be shut off by withholding the derived temporal features; for all other models, our remedy is an inference-time cue: insert a block of $L$ all-NaN timesteps at the seam (see \autoref{app:nan-ablation} for an ablation study on $L$). NaNs are accepted as missing values by every model we evaluate, so the \emph{NaN delimiter} requires no retraining and no architectural change. It merely signals that the two sides of the seam do not connect.

\begin{figure}[ht!]
    \centering
    \includegraphics[width=\linewidth]{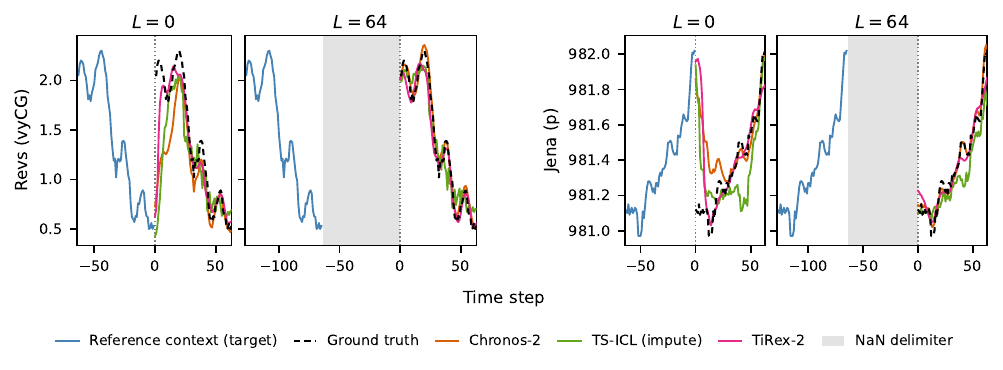}
\caption{\textbf{Oracle-context probe: the NaN delimiter stops models extrapolating across the seam.} \textbf{Left pair}: Revs, target \texttt{vyCG}, seven covariates. \textbf{Right pair}: Jena, target \texttt{p}, ten covariates. The performance gap is most legible when the window begins and ends at clearly different levels, as in these two instances. They illustrate the mechanism rather than estimate its average size, which \autoref{tab:nowcast-relmae} and \autoref{app:nan-ablation} measure.}
\label{fig:oracle_context_probe}
\end{figure}

\paragraph{The oracle-context probe.}
To qualitatively show the effectiveness of the NaN delimiter for models that the Noise Test (\autoref{sec:noise-test}) shows to possess a Y-mind, we construct an \emph{oracle} variant of Nowcasting, in which the Y-mind's burden is reduced to its minimum: the reference context is a copy of the current context that also includes the target channel\footnote{In terms of \autoref{equ:nowcast-def}, $C = H$, with $z_{s_i} = z_{t_i}$ and $c^{(k)}_{s_i} = c^{(k)}_{t_i}$ for all $i = 1, \ldots, H$ and $k = 1, \ldots, K$.}, so the Y-mind only needs to retrieve. We present this task both by plain stitching ($L = 0$) and with the NaN delimiter ($L = 64$). \autoref{fig:oracle_context_probe} shows two such instances.

\subsection{Results}
\label{sec:nowcasting-results}

\begin{table}[t]
\centering
\footnotesize
\setlength{\tabcolsep}{4pt}
\caption{\textbf{Nowcasting results}. Per window, the model's horizon error is normalized by that of a covariate-blind predictor built from the same randomly drawn reference context the model itself saw: the context median for relMAE, the context's empirical quantiles for relWQL. A value of $1$ means no better than this covariate-blind floor. Both metrics are aggregated by geometric mean over windows, then files, then channels, and finally over the three retrieval seeds $\{42, 0, 1\}$. relWQL is computed on the nine quantile levels $\{0.1, 0.2, \ldots, 0.9\}$ that every model emits natively. The floor's strength varies across test cases, so values are comparable within a column, not across columns. Across the three seeds no cell moves by more than $2.7\%$ in relative terms. $L$: length of the NaN delimiter. CPT: continued pre-training. $^{\dagger}$Moirai-1 (large) is reported from seed 42 alone in the Revs columns; the evidence that it possesses almost no cross-variate skill is already unambiguous, so the remaining seeds were not worth the compute. Best per column in \textbf{bold}.}
\label{tab:nowcast-relmae}
\begin{tabular}{l c *{8}{S[table-format=1.3]}}
\toprule
 & & \multicolumn{2}{c}{Jena (ss)} & \multicolumn{2}{c}{Jena (ws)} & \multicolumn{2}{c}{Revs} & \multicolumn{2}{c}{Beijing} \\
\cmidrule(lr){3-4} \cmidrule(lr){5-6} \cmidrule(lr){7-8} \cmidrule(lr){9-10}
 & {$L$} & {relMAE} & {relWQL} & {relMAE} & {relWQL} & {relMAE} & {relWQL} & {relMAE} & {relWQL} \\
\midrule
\multirow{2}{*}{Chronos-2} & 0 & 0.146 & 0.147 & 0.351 & 0.337 & 0.564 & 0.495 & 0.560 & 0.569 \\
 & 64 & 0.100 & 0.099 & 0.270 & 0.262 & 0.473 & 0.410 & 0.506 & 0.506 \\
\midrule
Chronos-2 (CPT, targeted) & 64 & 0.081 & 0.081 & \bfseries 0.162 & 0.170 & \bfseries 0.438 & \bfseries 0.388 & 0.460 & 0.463 \\
Chronos-2 (CPT, targeted + distill) & 64 & 0.086 & 0.087 & 0.165 & 0.179 & 0.444 & 0.391 & 0.450 & 0.454 \\
\midrule
\multirow{2}{*}{Moirai-1 (large)$^{\dagger}$} & 0 & 1.131 & 1.213 & 0.969 & 1.029 & 1.369 & 1.248 & 1.105 & 1.133 \\
 & 64 & 2.095 & 2.244 & 0.684 & 0.683 & 1.092 & 1.040 & 1.178 & 1.311 \\
\midrule
\multirow{2}{*}{TS-ICL (forecast)} & 0 & 0.716 & 0.725 & 0.970 & 0.934 & 0.898 & 0.825 & 0.752 & 0.753 \\
 & 64 & 0.764 & 0.795 & 0.965 & 0.932 & 0.995 & 0.935 & 0.989 & 1.096 \\
\midrule
\multirow{2}{*}{TS-ICL (impute)} & 0 & 0.764 & 0.791 & 0.742 & 0.686 & 1.195 & 1.077 & 0.960 & 0.976 \\
 & 64 & 0.600 & 0.628 & 0.660 & 0.618 & 1.001 & 0.897 & 0.840 & 0.831 \\
\midrule
\makecell[l]{TabPFN-TS-3\\(w/o derived features)} & 0 & \bfseries 0.011 & \bfseries 0.012 & 0.198 & \bfseries 0.166 & 0.459 & 0.405 & \bfseries 0.422 & \bfseries 0.421 \\
\midrule
\multirow{2}{*}{TiRex-2} & 0 & 0.150 & 0.154 & 0.379 & 0.359 & 0.560 & 0.495 & 0.609 & 0.610 \\
 & 64 & 0.150 & 0.155 & 0.315 & 0.307 & 0.505 & 0.440 & 0.596 & 0.596 \\
\bottomrule
\end{tabular}
\end{table}

\autoref{tab:nowcast-relmae} reports relMAE and relWQL, both relative to the covariate-blind floor, for each model on the four Nowcasting test cases. Three takeaways follow from it. \textbf{First, the Noise-Test ranking carries over.} With each model at its best inference-time configuration, TabPFN-TS-3 $>$ Chronos-2 $>$ TiRex-2 $>$ TS-ICL $>$ Moirai-1 on every case, exactly as in \autoref{tab:noise-contemporaneous}. \textbf{Second, the NaN delimiter delivers where there is cross-variate skill to unlock.} It improves Chronos-2 (open weights) and TS-ICL in impute mode on all four cases, by up to 32\% and 21\% respectively in relMAE and relWQL alike, and TiRex-2 on three of them. \textbf{Third, distribution-shift brittleness resurfaces.} On the cross-season variant of Jena (winter$\leftrightarrow$summer), all capable models degrade sharply although the physical relation is unchanged, a real-data instantiation of \autoref{sec:noise-failure-modes}. Note that the deterioration is already understated by relMAE, since the out-of-season context also severely weakens the baseline in the denominator.

The picture that emerges is consistent: what the Noise Test (\autoref{sec:noise-test}) measures in isolation tracks what Nowcasting achieves in practice. The inference-time remedy (the NaN delimiter) has taken us as far as it can. The next section (\autoref{sec:training}) further moves the intervention from inference to training.

\section{Folding Nowcasting into Training}
\label{sec:training}

Our evaluation protocols (\autoref{sec:noise-failure-modes} and \autoref{sec:nowcasting}) uncovered two major weaknesses of current TSFMs' cross-variate ICL: brittleness to distribution shift and easy preemption by the X-mind. Both can be traced to how these models are trained: on consecutive time series, where training pairs are invariably cut adjacently from a single recording, so the target's own history is always available and, given the autocorrelation and local smoothness typical of physical signals, almost always predictive. On such a diet every training objective rewards a well-tuned X-mind, while the Y-mind is underexercised. Our results with TabPFN-TS-3 fit this account: it is the only model that deviates from such a diet, by being pretrained on a synthetic tabular prior carrying no temporal order~\citep{tabpfn3report}, and it shows by far the strongest contemporaneous Y-mind in \autoref{sec:noise-contemporaneous} and is the best zero-shot model on all four Nowcasting cases in \autoref{sec:nowcasting-results}.

We therefore propose that disjoint contexts in general, and the Nowcasting task (\autoref{sec:nowcasting-def}) in particular, be folded explicitly into the (continued) pre-training of TSFMs: with the target's recent history withheld, inferring the cross-variate relation through the reference context becomes the only way to reduce the loss below the covariate-blind floor, so the training objective rewards the Y-mind directly. The remainder of this section puts the proposal to the test with a proof-of-concept recipe that improves Chronos-2 on Nowcasting and, importantly, does so without harming its X-mind.

\subsection{The Recipe}
\label{sec:cpt-recipe}

\paragraph{Synthesized data.}
The training data reuses the Noise Test generator (\autoref{sec:noise-test}), repurposed and adapted from a diagnostic into a training diet, as the steps for generating one training instance show:
\begin{enumerate}
\item \textbf{Structured base channels, instead of noise.} Two members, each containing three base channels, are drawn independently from KernelSynth, a Gaussian-process prior with randomly composed kernels \citep{ansari2024chronos}, and standardized jointly. Making the covariates pure noise served, in the diagnostic Noise Test, to silence the X-mind for clean \emph{attribution}; in training this is counterproductive, because suppressing the X-mind in the face of a disjoint context is precisely the skill the model is meant to acquire, not one it should be exempted from.
\item \textbf{Distribution shift.} Each member adds its own per-channel level offset drawn from $\mathcal{U}(-5, 5)$, so the two occupy different ranges, a deliberate counter to the brittleness uncovered in \autoref{sec:noise-failure-modes}.
\item \textbf{A shared dependency DAG.} To each member, eight derived channels are added one at a time, each computed from $1$--$4$ channels already present through a transform drawn from the Noise Test library (\autoref{app:transforms}) of linear and nonlinear families with randomized parameters and no lags (\autoref{equ:relation} with $\delta_j = 0$). Since every channel depends only on earlier ones, this is a directed acyclic graph (DAG), generalizing the Noise Test's single target map into a dense web of compositional cross-variate relations. The same DAG is applied to both members, so they share the same relations while differing in realization and range, like two disjoint recordings of one system.
\item \textbf{Reference context and current context.} One member furnishes the reference context, the other the current context, in which one of the eleven channels, drawn at random, is withheld as the target.
\item \textbf{NaN delimiter.} A 64-step NaN delimiter (\autoref{sec:nowcasting-delimiter}) is inserted between the two contexts.
\end{enumerate}

\paragraph{Targeted training.}
Continuing the pre-training of the open-weights Chronos-2 on synthetic data is a continual-learning problem in disguise: the new capability (stronger nowcasting) must be acquired without forgetting the old one (forecasting instilled from large-scale pre-training). Rather than relying on standard continual-learning remedies such as distillation, we exploit the fact that Chronos-2's architecture already separates the two minds structurally: its group-attention layers are the only place where information crosses variates, while within-variate dynamics are carried by the remaining, time-wise pathway~\citep{ansari2025chronos2}. We therefore \textbf{update only the group-attention parameters} and freeze everything else, biasing the adaptation toward the Y-mind by construction. Starting from the open-weights checkpoint, we train the group-attention parameters ($28.3$M of $119.5$M) for $10{,}000$ steps on $16{,}384$ synthetic Nowcasting instances with a lightly modified Chronos-2 fine-tuning pipeline and untuned hyperparameters, and keep the checkpoint with the lowest loss on $2{,}048$ held-out instances (see \autoref{app:cpt-details} for details).

\subsection{Results}
\label{sec:cpt-results}

\begin{figure}[ht!]
    \centering
    \includegraphics[width=0.95\linewidth]{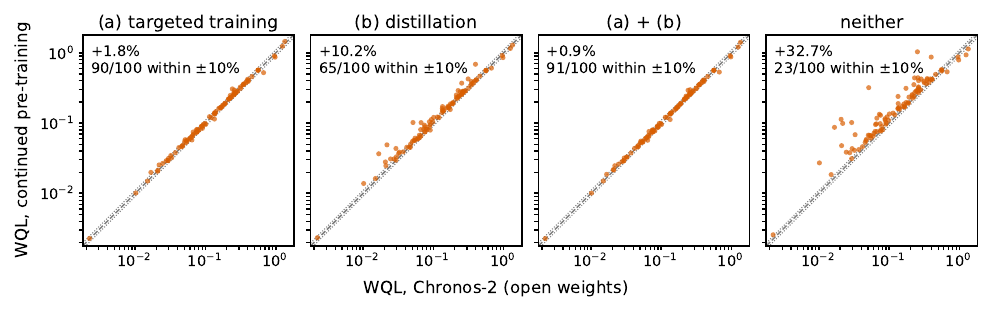}
    \caption{\textbf{Fev-bench results after continued pre-training}, by ingredient: (a) targeted training (only group attention is trained; the final recipe), (b) distillation on ordinary forecasting instances, both, and neither. Each point is one of the 100 tasks, comparing its WQL to that of the Chronos-2 open weights, with cross learning off; the dotted lines mark $\pm 10\%$. Each panel reports the change in geometric-mean WQL and how many tasks stay within $\pm 10\%$. See \autoref{fig:fevbench-full} for WQL and MASE under both cross-learning settings.}
\label{fig:fevbench}
\end{figure}

\textbf{The training recipe improves Nowcasting on all four test cases} of \autoref{tab:nowcast-relmae} (CPT, targeted), by 7-40\% in relMAE and 5-35\% in relWQL. The performance gain is the largest on cross-season Jena, consistent with the distribution shift deliberately built into the training data. This lifts Chronos-2 past TabPFN-TS-3 on cross-season Jena and on Revs, and closes more than half of the remaining gap on Beijing. Importantly, the model's \textbf{forecasting capability is largely preserved}, as shown by the fev-bench results in \autoref{fig:fevbench}(a). We also conducted an ablation study on targeted training and additional distillation, showing \textbf{targeted training \textit{alone} is effective and sufficient}: adding distillation to our recipe preserves forecasting only marginally better (\autoref{fig:fevbench}), while its nowcasting is worse on three of the four cases in \autoref{tab:nowcast-relmae}.

\section{Limitations and Future Directions}

\textbf{Delimiters beyond NaNs.} The NaN delimiter (\autoref{sec:nowcasting-delimiter}) is a data-level workaround, and its effect depends on how each model handles missing values. Learnable separators in the spirit of \citet{faw2025incontext}, or positional handling that encodes the seam directly, may present disjoint contexts to a model more faithfully.

\textbf{Training beyond the proof of concept.} Our recipe in \autoref{sec:training} covers one model, one synthetic diet, and continued pre-training only, and it relies on Chronos-2's structural separation of the two minds, which other architectures may not offer in the same form. Folding disjoint contexts into full-scale pre-training, across architectures, with enriched cross-variate relations, remains open.

\textbf{Architectural limiting factors.} Some failure modes may be structural rather than trainable. For example, TabPFN-TS-3 regresses each row's target on that row's features, so under a lagged relation the information it needs never appears in the row being predicted, and a single step of lag already brings it to the floor (\autoref{tab:lagged-full}). Similarly, Chronos-2's group attention mixes variates only at the same 16-step patch position, so longer lags must be composed through time attention across layers. We leave to future work whether this bounds the model's reach for lagged relations and whether training can extend it.

\textbf{A systematic Nowcasting benchmark.} The field lacks a large-scale benchmark for zero-shot Nowcasting: our own evaluation spans only three domains, hand-picked for strong covariate--target coupling. Beyond scale and domain coverage, a key design requirement will be to measure covariate sufficiency, reporting alongside TSFM scores the accuracy of a supervised model trained on abundant co-observed data from the same system. Wherever that supervised model succeeds, a TSFM's failure is attributable to itself rather than the task, which resolves the confound between model failure and task impossibility noted in \autoref{sec:nowcasting-data}.

\section{Conclusion}

This paper is an exploration of gaps in the current landscape of multivariate Time-Series Foundation Models (TSFMs), and of the two entangled capabilities required to navigate them: within-variate forecasting and cross-variate ICL, which we referred to as the model's ``X-mind'' and ``Y-mind'' respectively.

We first identified an \emph{evaluation gap}: consecutive forecasting protocols never isolate cross-variate ICL. We bridged it with the Noise Test, which silences the X-mind by design, and the Nowcasting task, which carries the question to real data through disjoint contexts. The evaluations then exposed a \emph{capability gap}: no model we tested possesses a robust Y-mind, and the shortfalls are largely shared: brittleness to distribution shift, lags, and preemption by the X-mind. These in turn trace back to a \emph{methodological gap}: training pairs are invariably cut adjacently from a single recording, a regime that leaves the Y-mind underexercised. We therefore advocate folding disjoint contexts into pre-training, and our proof-of-concept continued pre-training of Chronos-2 narrows the capability gap on Nowcasting at almost no cost to forecasting (\autoref{sec:training}).

As the field gravitates toward foundational, attention-based architectures, we must be careful not to obscure limitations behind aggregate benchmark scores. The multivariate capabilities we want must be measured properly, and trained for deliberately. Let us mind the gap, and move forward together.

\bibliography{main}

\begin{thebibliography}{31}
\providecommand{\natexlab}[1]{#1}
\providecommand{\url}[1]{\texttt{#1}}
\expandafter\ifx\csname urlstyle\endcsname\relax
  \providecommand{\doi}[1]{doi: #1}\else
  \providecommand{\doi}{doi: \begingroup \urlstyle{rm}\Url}\fi

\bibitem[Aksu et~al.(2024)Aksu, Woo, Liu, Liu, Liu, Savarese, Xiong, and Sahoo]{aksu2024giftevalbenchmarkgeneraltime}
Taha Aksu, Gerald Woo, Juncheng Liu, Xu~Liu, Chenghao Liu, Silvio Savarese, Caiming Xiong, and Doyen Sahoo.
\newblock Gift-eval: A benchmark for general time series forecasting model evaluation, 2024.
\newblock URL \url{https://arxiv.org/abs/2410.10393}.

\bibitem[Ansari et~al.(2024)Ansari, Stella, Turkmen, Zhang, Mercado, Shen, Shchur, Rangapuram, Arango, Kapoor, Zschiegner, Maddix, Wang, Mahoney, Torkkola, Wilson, Bohlke-Schneider, and Wang]{ansari2024chronos}
Abdul~Fatir Ansari, Lorenzo Stella, Caner Turkmen, Xiyuan Zhang, Pedro Mercado, Huibin Shen, Oleksandr Shchur, Syama~Sundar Rangapuram, Sebastian~Pineda Arango, Shubham Kapoor, Jasper Zschiegner, Danielle~C. Maddix, Hao Wang, Michael~W. Mahoney, Kari Torkkola, Andrew~Gordon Wilson, Michael Bohlke-Schneider, and Yuyang Wang.
\newblock Chronos: Learning the language of time series.
\newblock \emph{Transactions on Machine Learning Research}, 2024.
\newblock URL \url{https://openreview.net/forum?id=gerNCVqqtR}.

\bibitem[Ansari et~al.(2025)Ansari, Shchur, Küken, Auer, Han, Mercado, Rangapuram, Shen, Stella, Zhang, Goswami, Kapoor, Maddix, Guerron, Hu, Yin, Erickson, Desai, Wang, Rangwala, Karypis, Wang, and Bohlke-Schneider]{ansari2025chronos2}
Abdul~Fatir Ansari, Oleksandr Shchur, Jaris Küken, Andreas Auer, Boran Han, Pedro Mercado, Syama~Sundar Rangapuram, Huibin Shen, Lorenzo Stella, Xiyuan Zhang, Mononito Goswami, Shubham Kapoor, Danielle~C. Maddix, Pablo Guerron, Tony Hu, Junming Yin, Nick Erickson, Prateek~Mutalik Desai, Hao Wang, Huzefa Rangwala, George Karypis, Yuyang Wang, and Michael Bohlke-Schneider.
\newblock Chronos-2: From univariate to universal forecasting, 2025.
\newblock URL \url{https://arxiv.org/abs/2510.15821}.

\bibitem[{AutoGluon}(2026)]{fevbench_leaderboard}
{AutoGluon}.
\newblock fev-bench leaderboard.
\newblock \url{https://huggingface.co/spaces/autogluon/fev-bench}, 2026.
\newblock Accessed 2026-09-09.

\bibitem[Berthelier et~al.(2026)Berthelier, Baranova, Pantea, Naour, Petralia, Nabil, and Palpanas]{berthelier2026}
Gaspard Berthelier, Mariia Baranova, Andrei-Tiberiu Pantea, Etienne~Le Naour, Adrien Petralia, Tahar Nabil, and Themis Palpanas.
\newblock Investigating simple target-covariate relationships for chronos-2 and tabpfn-ts, 2026.
\newblock URL \url{https://arxiv.org/abs/2605.12200}.

\bibitem[Brandt et~al.(2025)Brandt, P{\"u}tz, Greiff, Lew, Subosits, Hilbert, and Bartz-Beielstein]{brandt2025from}
Jens~U. Brandt, Noah~C. P{\"u}tz, Marcus Greiff, Thomas~Jonathan Lew, John Subosits, Marc Hilbert, and Thomas Bartz-Beielstein.
\newblock From faults to features: Pretraining to learn robust representations against sensor failures.
\newblock In \emph{The Thirty-ninth Annual Conference on Neural Information Processing Systems}, 2025.
\newblock URL \url{https://openreview.net/forum?id=9aElHWiZ72}.

\bibitem[Brandt et~al.(2026)Brandt, Puetz, George, Kumar, Raponi, Hilbert, Bäck, and Bartz-Beielstein]{brandt2026muvis}
Jens~U. Brandt, Noah~C. Puetz, Jobel~Jose George, Niharika~Vinay Kumar, Elena Raponi, Marc Hilbert, Thomas Bäck, and Thomas Bartz-Beielstein.
\newblock Muvis: Multimodal virtual sensing benchmark, 2026.
\newblock URL \url{https://arxiv.org/abs/2603.24602}.

\bibitem[Brown et~al.(2020)Brown, Mann, Ryder, Subbiah, Kaplan, Dhariwal, Neelakantan, Shyam, Sastry, Askell, Agarwal, Herbert-Voss, Krueger, Henighan, Child, Ramesh, Ziegler, Wu, Winter, Hesse, Chen, Sigler, Litwin, Gray, Chess, Clark, Berner, McCandlish, Radford, Sutskever, and Amodei]{brown_language_2020}
Tom Brown, Benjamin Mann, Nick Ryder, Melanie Subbiah, Jared~D Kaplan, Prafulla Dhariwal, Arvind Neelakantan, Pranav Shyam, Girish Sastry, Amanda Askell, Sandhini Agarwal, Ariel Herbert-Voss, Gretchen Krueger, Tom Henighan, Rewon Child, Aditya Ramesh, Daniel Ziegler, Jeffrey Wu, Clemens Winter, Chris Hesse, Mark Chen, Eric Sigler, Mateusz Litwin, Scott Gray, Benjamin Chess, Jack Clark, Christopher Berner, Sam McCandlish, Alec Radford, Ilya Sutskever, and Dario Amodei.
\newblock Language models are few-shot learners.
\newblock In H.~Larochelle, M.~Ranzato, R.~Hadsell, M.F. Balcan, and H.~Lin (eds.), \emph{Advances in Neural Information Processing Systems}, volume~33, pp.\  1877--1901. Curran Associates, Inc., 2020.
\newblock URL \url{https://proceedings.neurips.cc/paper_files/paper/2020/file/1457c0d6bfcb4967418bfb8ac142f64a-Paper.pdf}.

\bibitem[Browning(1982)]{browning1982nowcasting}
K.A. Browning.
\newblock \emph{Nowcasting}.
\newblock Academic Press, 1982.
\newblock ISBN 9780121377601.
\newblock URL \url{https://books.google.com/books?id=YjVRAAAAMAAJ}.

\bibitem[Das et~al.(2024)Das, Kong, Sen, and Zhou]{timesfm}
Abhimanyu Das, Weihao Kong, Rajat Sen, and Yichen Zhou.
\newblock A decoder-only foundation model for time-series forecasting.
\newblock In \emph{Proceedings of the 41st International Conference on Machine Learning}, 2024.

\bibitem[Farrelly \& Wellstead(1996)Farrelly and Wellstead]{558920}
J.~Farrelly and P.~Wellstead.
\newblock Estimation of vehicle lateral velocity.
\newblock In \emph{Proceedings of the 1996 {IEEE} International Conference on Control Applications, held together with the {IEEE} International Symposium on Intelligent Control}, pp.\  552--557, 1996.
\newblock \doi{10.1109/CCA.1996.558920}.

\bibitem[Faw et~al.(2025)Faw, Sen, Zhou, and Das]{faw2025incontext}
Matthew Faw, Rajat Sen, Yichen Zhou, and Abhimanyu Das.
\newblock In-context fine-tuning for time-series foundation models.
\newblock In \emph{Forty-second International Conference on Machine Learning}, 2025.
\newblock URL \url{https://openreview.net/forum?id=uxzgGLWPj2}.

\bibitem[Ghoroghchian et~al.(2026)Ghoroghchian, Zhang, Han, Labach, and Stein]{ghoroghchian2026}
Nafiseh Ghoroghchian, Haipeng Zhang, Shuyi Han, Alex Labach, and George Stein.
\newblock Foundations without fundamentals: Zero-shot blind spots in time series {FMs}.
\newblock In \emph{ICML 2026 Workshop on Foundation Models for Structured Data}, 2026.
\newblock URL \url{https://openreview.net/forum?id=iIRdd86Xkr}.
\newblock arXiv:2610.02058.

\bibitem[Giannone et~al.(2007)Giannone, Reichlin, and Small]{giannone_nowcasting_2007}
Domenico Giannone, Lucrezia Reichlin, and David~H Small.
\newblock Nowcasting gdp and inflation: The real-time informational content of macroeconomic data releases.
\newblock Money Macro and Finance (MMF) Research Group Conference 2006 164, Money Macro and Finance Research Group, Feb 2007.
\newblock URL \url{https://ideas.repec.org/p/mmf/mmfc06/164.html}.

\bibitem[Götz et~al.(2026)Götz, Peiss, Sauer, Sass, Bagdonat, Günnemann, and Schwinn]{gotz2026scalablemultitaskmodelvirtual}
Leon Götz, Lars~Frederik Peiss, Erik Sauer, Andreas~Udo Sass, Thorsten Bagdonat, Stephan Günnemann, and Leo Schwinn.
\newblock A scalable multi-task model for virtual sensors, 2026.
\newblock URL \url{https://arxiv.org/abs/2601.20634}.

\bibitem[Hollmann et~al.(2023)Hollmann, Müller, Eggensperger, and Hutter]{hollmann2023tabpfntransformersolvessmall}
Noah Hollmann, Samuel Müller, Katharina Eggensperger, and Frank Hutter.
\newblock Tabpfn: A transformer that solves small tabular classification problems in a second, 2023.
\newblock URL \url{https://arxiv.org/abs/2207.01848}.

\bibitem[Hoo et~al.(2026)Hoo, M{\"u}ller, Salinas, and Hutter]{hoo2026from}
Shi~Bin Hoo, Samuel M{\"u}ller, David Salinas, and Frank Hutter.
\newblock From tables to time: Extending tab{PFN}-v2 to time series forecasting.
\newblock \emph{Transactions on Machine Learning Research}, 2026.
\newblock ISSN 2835-8856.
\newblock URL \url{https://openreview.net/forum?id=KIkQj8VOUY}.

\bibitem[Hyndman \& Koehler(2006)Hyndman and Koehler]{hyndman2006another}
Rob~J Hyndman and Anne~B Koehler.
\newblock Another look at measures of forecast accuracy.
\newblock \emph{International journal of forecasting}, 22\penalty0 (4):\penalty0 679--688, 2006.

\bibitem[Kegelman et~al.(2017)Kegelman, Harbott, and Gerdes]{kegelman2017insights}
John~C Kegelman, Lene~K Harbott, and J~Christian Gerdes.
\newblock Insights into vehicle trajectories at the handling limits: analysing open data from race car drivers.
\newblock \emph{Vehicle system dynamics}, 55\penalty0 (2):\penalty0 191--207, 2017.

\bibitem[Khwaja et~al.(2026)Khwaja, Lettieri, Woo, Belouadah, Cenac, Jarry, Paquin, Zhao, Zhukov, Abou-Amal, Liu, Talwalkar, and Asker]{khwaja2026toto20timeseries}
Emaad Khwaja, Chris Lettieri, Gerald Woo, Eden Belouadah, Marc Cenac, Guillaume Jarry, Enguerrand Paquin, Xunyi Zhao, Viktoriya Zhukov, Othmane Abou-Amal, Chenghao Liu, Ameet Talwalkar, and David Asker.
\newblock Toto 2.0: Time series forecasting enters the scaling era, 2026.
\newblock URL \url{https://arxiv.org/abs/2605.20119}.

\bibitem[Le~Naour et~al.(2026)Le~Naour, Nabil, and Petralia]{naour2026tsicl}
Etienne Le~Naour, Tahar Nabil, and Adrien Petralia.
\newblock Ts-icl: A flexible time-indexed foundation model for time series via in-context learning, 2026.
\newblock URL \url{https://arxiv.org/abs/2606.05878v2}.

\bibitem[{Max Planck Institute for Biogeochemistry}(2009--2016)]{jena_climate}
{Max Planck Institute for Biogeochemistry}.
\newblock Jena climate dataset.
\newblock \url{https://www.bgc-jena.mpg.de/wetter/}, 2009--2016.
\newblock Accessed: 2026.

\bibitem[Podest et~al.(2026)Podest, Pichler, Bürger, Zólyomi, Voggenberger, Berghammer, Klotz, Böck, Klambauer, and Hochreiter]{podest2026tirex2generalizingtirexmultivariate}
Patrick Podest, Marco Pichler, Elias Bürger, Levente Zólyomi, Bernhard Voggenberger, Wilhelm Berghammer, Daniel Klotz, Sebastian Böck, Günter Klambauer, and Sepp Hochreiter.
\newblock Tirex-2: Generalizing tirex to multivariate data and streaming, 2026.
\newblock URL \url{https://arxiv.org/abs/2607.01204}.

\bibitem[{Prior Labs Team}(2026)]{tabpfn3report}
{Prior Labs Team}.
\newblock {TabPFN-3}: Technical report.
\newblock Technical report, Prior Labs, May 2026.
\newblock URL \url{https://storage.googleapis.com/prior-labs-tabpfn-public/reports/TabPFN_3_model_report.pdf}.

\bibitem[Radford et~al.(2021)Radford, Kim, Hallacy, Ramesh, Goh, Agarwal, Sastry, Askell, Mishkin, Clark, Krueger, and Sutskever]{radford2021clip}
Alec Radford, Jong~Wook Kim, Chris Hallacy, Aditya Ramesh, Gabriel Goh, Sandhini Agarwal, Girish Sastry, Amanda Askell, Pamela Mishkin, Jack Clark, Gretchen Krueger, and Ilya Sutskever.
\newblock Learning transferable visual models from natural language supervision.
\newblock In Marina Meila and Tong Zhang (eds.), \emph{Proceedings of the 38th International Conference on Machine Learning}, volume 139 of \emph{Proceedings of Machine Learning Research}, pp.\  8748--8763. PMLR, 18--24 Jul 2021.
\newblock URL \url{https://proceedings.mlr.press/v139/radford21a.html}.

\bibitem[Rasul et~al.(2024)Rasul, Ashok, Williams, Ghonia, Bhagwatkar, Khorasani, Bayazi, Adamopoulos, Riachi, Hassen, Biloš, Garg, Schneider, Chapados, Drouin, Zantedeschi, Nevmyvaka, and Rish]{rasul2024lagllama}
Kashif Rasul, Arjun Ashok, Andrew~Robert Williams, Hena Ghonia, Rishika Bhagwatkar, Arian Khorasani, Mohammad Javad~Darvishi Bayazi, George Adamopoulos, Roland Riachi, Nadhir Hassen, Marin Biloš, Sahil Garg, Anderson Schneider, Nicolas Chapados, Alexandre Drouin, Valentina Zantedeschi, Yuriy Nevmyvaka, and Irina Rish.
\newblock Lag-llama: Towards foundation models for probabilistic time series forecasting, 2024.
\newblock URL \url{https://arxiv.org/abs/2310.08278}.

\bibitem[Shchur et~al.(2026)Shchur, Ansari, Turkmen, Stella, Erickson, Guerron, Bohlke-Schneider, and Wang]{shchur2026fevbenchrealisticbenchmarktime}
Oleksandr Shchur, Abdul~Fatir Ansari, Caner Turkmen, Lorenzo Stella, Nick Erickson, Pablo Guerron, Michael Bohlke-Schneider, and Yuyang Wang.
\newblock fev-bench: A realistic benchmark for time series forecasting, 2026.
\newblock URL \url{https://arxiv.org/abs/2509.26468}.

\bibitem[Tan et~al.(2020)Tan, Bergmeir, Petitjean, and Webb]{Tan2020MonashUU}
Chang~Wei Tan, C.~Bergmeir, François Petitjean, and Geoffrey~I. Webb.
\newblock Monash university, uea, {UCR} time series regression archive.
\newblock \emph{ArXiv}, abs/2006.10996, 2020.
\newblock URL \url{https://api.semanticscholar.org/CorpusID:219955487}.

\bibitem[Woo et~al.(2024)Woo, Liu, Kumar, Xiong, Savarese, and Sahoo]{woo2024moirai}
Gerald Woo, Chenghao Liu, Akshat Kumar, Caiming Xiong, Silvio Savarese, and Doyen Sahoo.
\newblock Unified training of universal time series forecasting transformers.
\newblock In \emph{Forty-first International Conference on Machine Learning}, 2024.

\bibitem[Wu et~al.(2026)Wu, He, Cao, Fan, and Liu]{wu2026understanding}
Dennis Wu, Yihan He, Yuan Cao, Jianqing Fan, and Han Liu.
\newblock {UNDERSTANDING} {TRANSFORMERS} {FOR} {TIME} {SERIES} {FORECASTING}: A {CASE} {STUDY} {ON} {MOIRAI}.
\newblock In \emph{The Fourteenth International Conference on Learning Representations}, 2026.
\newblock URL \url{https://openreview.net/forum?id=iAPSx90gwJ}.

\bibitem[Zhang et~al.(2017)Zhang, Guo, Dong, He, Xu, and Chen]{zhang2017cautionary}
Shuyi Zhang, Bin Guo, Anlan Dong, Jing He, Ziping Xu, and Song~Xi Chen.
\newblock Cautionary tales on air-quality improvement in beijing.
\newblock \emph{Proceedings of the Royal Society A: Mathematical, Physical and Engineering Sciences}, 473\penalty0 (2205), 2017.

\end{thebibliography}
\bibliographystyle{tmlr}

\appendix
\section{The Transformation Library}
\label{app:transforms}

Both the Noise Test targets (\autoref{sec:noise-test}) and the synthetic training data (\autoref{sec:training}) are built from a fixed library of parametric transform families, each realizing one instance of the map $g$ in \autoref{equ:relation}. The families are grouped by their arity $m$, the number of source channels they consume. Whenever a derived channel is created, the arity $m$ is first drawn from $\{1, 2, 3, 4\}$ with probabilities $0.15, 0.40, 0.30, 0.15$, renormalized over the arities that the channels computed so far can supply; $m$ distinct source channels are then selected uniformly at random from those channels, and finally one family of arity $m$ is chosen uniformly at random, with its parameters sampled independently from the ranges in \autoref{tab:transforms}. We write $\sigma(u) = 1/(1+e^{-u})$ for the logistic sigmoid; a coefficient range written $\pm[a,b]$ denotes a magnitude drawn from $\mathrm{Unif}[a,b]$ paired with an independent random sign. Sign-preserving powers and logarithms act on $|x|$ (and use $\log(1+|x|)$), so every family stays well defined on negative inputs; sigmoid and exponential arguments are clipped, and each channel is clamped to $\pm 10^{6}$ with any residual non-finite value mapped to $0$, keeping the whole library numerically safe.

In the lagged Noise Test (\autoref{app:lagged-full}), every source link of a family is independently delayed by $\delta \sim \mathrm{Unif}\{1, \dots, \delta_{\max}\}$, so any family in \autoref{tab:transforms} can also act on delayed inputs. The first $\delta$ steps of a delayed source then have no predecessor; they are back-filled with the source's first value rather than left as NaN, which would propagate into the target, and since the fill touches at most the first $\delta_{\max}$ steps of the context and never the horizon, it does not affect what is scored.

\begin{table}[ht]
\centering
\footnotesize
\caption{The transformation library, grouped by arity $m$. Inputs are denoted $x_0, x_1, \dots$; $\sigma$ is the logistic sigmoid; $\pm[a,b]$ denotes a magnitude in $[a,b]$ with a random sign. All ranges are sampled uniformly and independently.}
\label{tab:transforms}
\begin{tabular}{lll}
\toprule
Name & Transform $g$ & Parameter ranges \\
\midrule
\multicolumn{3}{l}{\emph{Single-source} ($m=1$)} \\
\texttt{linear} & $c_0 x_0 + b$ & $c_0\in[-2,2],\ b\in[-1,1]$ \\
\texttt{power} & $a\,\mathrm{sign}(x_0)\,|x_0|^{p} + b$ & $a\in\pm[0.5,2],\ p\in[0.3,2],\ b\in[-1,1]$ \\
\texttt{tanh} & $a\tanh(b x_0) + c$ & $a\in[1,5],\ b\in[0.1,2],\ c\in[-1,1]$ \\
\texttt{log} & $a\,\mathrm{sign}(x_0)\,\log(1+|x_0|) + b$ & $a\in\pm[0.5,3],\ b\in[-1,1]$ \\
\addlinespace
\multicolumn{3}{l}{\emph{Two-source} ($m=2$)} \\
\texttt{linear} & $c_0 x_0 + c_1 x_1 + b$ & $c_i\in[-2,2],\ b\in[-1,1]$ \\
\texttt{product} & $a\,x_0 x_1 + b$ & $a\in\pm[0.1,2],\ b\in[-1,1]$ \\
\texttt{sigmoid\_gate} & $a\,x_0\,\sigma(b x_1) + c$ & $a\in\pm[0.5,3],\ b\in[0.5,3],\ c\in[-1,1]$ \\
\texttt{sin\_modulation} & $a\,x_0\sin(b x_1) + c$ & $a\in\pm[0.5,2],\ b\in[0.1,2],\ c\in[-1,1]$ \\
\texttt{power\_interaction} & $a\,\mathrm{sign}(x_0)\,|x_0|^{p} x_1 + b$ & $a\in\pm[0.1,1],\ p\in[0.3,1.5],\ b\in[-1,1]$ \\
\texttt{exp\_decay} & $a\,x_0\,e^{-|b x_1|} + c$ & $a\in\pm[0.5,3],\ b\in[0.1,1],\ c\in[-1,1]$ \\
\addlinespace
\multicolumn{3}{l}{\emph{Three-source} ($m=3$)} \\
\texttt{linear} & $c_0 x_0 + c_1 x_1 + c_2 x_2 + b$ & $c_i\in[-2,2],\ b\in[-1,1]$ \\
\texttt{linear\_interaction} & $a\,x_0 + b\,x_1 x_2 + c$ & $a\in[-2,2],\ b,c\in[-1,1]$ \\
\texttt{triple\_product} & $a\,x_0 x_1 x_2 + b$ & $a\in\pm[0.1,1.5],\ b\in[-1,1]$ \\
\texttt{tanh\_gated\_combo} & $a\tanh(b x_0)\,x_1 + c\,x_2$ & $a\in\pm[0.5,3],\ b\in[0.2,2],\ c\in[-2,2]$ \\
\texttt{sin\_with\_linear} & $a\,x_0\sin(b x_1) + c\,x_2$ & $a\in\pm[0.5,2],\ b\in[0.1,2],\ c\in[-2,2]$ \\
\texttt{sigmoid\_weighted\_sum} & $a\,x_0\,\sigma(b x_1) + c\,x_2$ & $a\in\pm[0.5,3],\ b\in[0.5,3],\ c\in[-2,2]$ \\
\texttt{power\_with\_linear} & $a\,\mathrm{sign}(x_0)\,|x_0|^{p} x_1 + c\,x_2$ & $a\in\pm[0.1,1],\ p\in[0.3,1.5],\ c\in[-2,2]$ \\
\texttt{exp\_decay\_combo} & $a\,x_0\,e^{-|b x_1|} + c\,x_2$ & $a\in\pm[0.5,3],\ b\in[0.1,1],\ c\in[-2,2]$ \\
\addlinespace
\multicolumn{3}{l}{\emph{Four-source} ($m=4$)} \\
\texttt{pairwise\_products} & $a\,x_0 x_1 + b\,x_2 x_3 + c$ & $a,b\in\pm[0.1,1.5],\ c\in[-1,1]$ \\
\texttt{triple\_plus\_linear} & $a\,x_0 x_1 x_2 + b\,x_3 + c$ & $a\in\pm[0.1,1],\ b\in[-2,2],\ c\in[-1,1]$ \\
\texttt{sin\_product\_combo} & $a\,x_0\sin(b x_1) + c\,x_2 x_3$ & $a\in\pm[0.5,2],\ b\in[0.1,2],\ c\in\pm[0.1,1.5]$ \\
\texttt{double\_gate} & $a\,x_0\,\sigma(b x_1) + c\,x_2\,\sigma(d x_3)$ & $a,c\in\pm[0.5,3],\ b,d\in[0.5,3]$ \\
\texttt{quad\_power\_mix} & $a\,\mathrm{sign}(x_0)\,|x_0|^{p} x_1 + b\,x_2 x_3 + c$ & $a\in\pm[0.1,1],\ p\in[0.3,1.5],\ b\in\pm[0.1,1],\ c\in[-1,1]$ \\
\bottomrule
\end{tabular}
\end{table}

\section{Construction of Distribution-shift Noise Test}
\label{app:shift-construction}

The distribution-shift variant of the Noise Test in \autoref{sec:noise-failure-modes} progressively moves the horizon covariates out of the region covered by the context while keeping the horizon target at its in-distribution values. Each instance starts from its contemporaneous counterpart in \autoref{sec:noise-contemporaneous} with the same seed. The context is left untouched; only the horizon covariates are modified, in the following three steps.

\paragraph{Shift direction.} Let $\mathcal{K} = \{k_1, \dots, k_m\}$ denote the source subset of \autoref{equ:relation}; the remaining $K - m$ covariates do not enter the map $g$ and act as distractors. Viewing $g$ as a function of all $K$ covariates, we expand it around the context operating point $\bar{c} \in \mathbb{R}^K$, the per-channel covariate mean over the context, computing its gradient $J = \nabla g(\bar{c})$ and Hessian $H = \nabla^2 g(\bar{c})$ by central finite differences. The displacement is confined to the source channels, since moving distractors would leave the target unchanged trivially while the informative covariates stay in distribution. Let $J_\mathcal{K} \in \mathbb{R}^m$ and $H_\mathcal{K} \in \mathbb{R}^{m \times m}$ denote the restrictions of $J$ and $H$ to the source coordinates, and let $N \in \mathbb{R}^{m \times (m-1)}$ be an orthonormal basis of the null space of $J_\mathcal{K}^\top$, i.e., the directions in source space along which the target is unchanged to first order. Let further $\lambda_{\min}, v_{\min}$ and $\lambda_{\max}, v_{\max}$ be the extreme eigenpairs of the projected curvature $M = N^\top H_\mathcal{K} N$. Among the first-order-preserving directions we select one that also cancels the second-order change: if $M$ is indefinite we take $v = \sqrt{\lambda_{\max}}\, v_{\min} + \sqrt{-\lambda_{\min}}\, v_{\max}$, for which $v^\top M v = 0$; otherwise we take the eigenvector of $M$ with the smallest $|\lambda|$. The displacement $\Delta \in \mathbb{R}^K$ has $\Delta_\mathcal{K} = \pm \rho\, N v / \lVert N v \rVert$ with a random sign and $\Delta_k = 0$ for $k \notin \mathcal{K}$, so $\rho$ is its Euclidean norm in normalized covariate units. Direction and sign depend only on the seed, so the sweep over $\rho$ rescales one fixed displacement per instance.

\paragraph{Level-set projection.} The displacement in the previous step preserves the target only up to second order, which does not suffice at large $\rho$ for strongly nonlinear maps. At each horizon timestep $t$, the shifted covariate vector is therefore projected onto the level set $\{c : g(c) = z_t\}$ of its original target value: starting from $x = c_t + \Delta$, we iterate the Newton step $x \leftarrow x - \big(g(x) - z_t\big)\, \nabla g(x) / \lVert \nabla g(x) \rVert^2$ until $|g(x) - z_t| \le 10^{-6}\, r$, where $r$ is the range (maximum minus minimum) of the target over the context, for at most 50 steps, and take the final iterate as the projected covariate vector $\tilde{c}_t$. Since $\nabla g$ vanishes on the distractors, only the source covariates move. The horizon target is then recomputed according to $g$ from the shifted covariates. Over all retained instances and all $\rho$ in our experiment, the residual $|g(\tilde{c}_t) - z_t|$ never exceeds $7.8 \times 10^{-6}\, r$, so the target is held at its unshifted value to numerical precision.

\begin{figure}[ht!]
    \centering
    \includegraphics[width=0.95\linewidth]{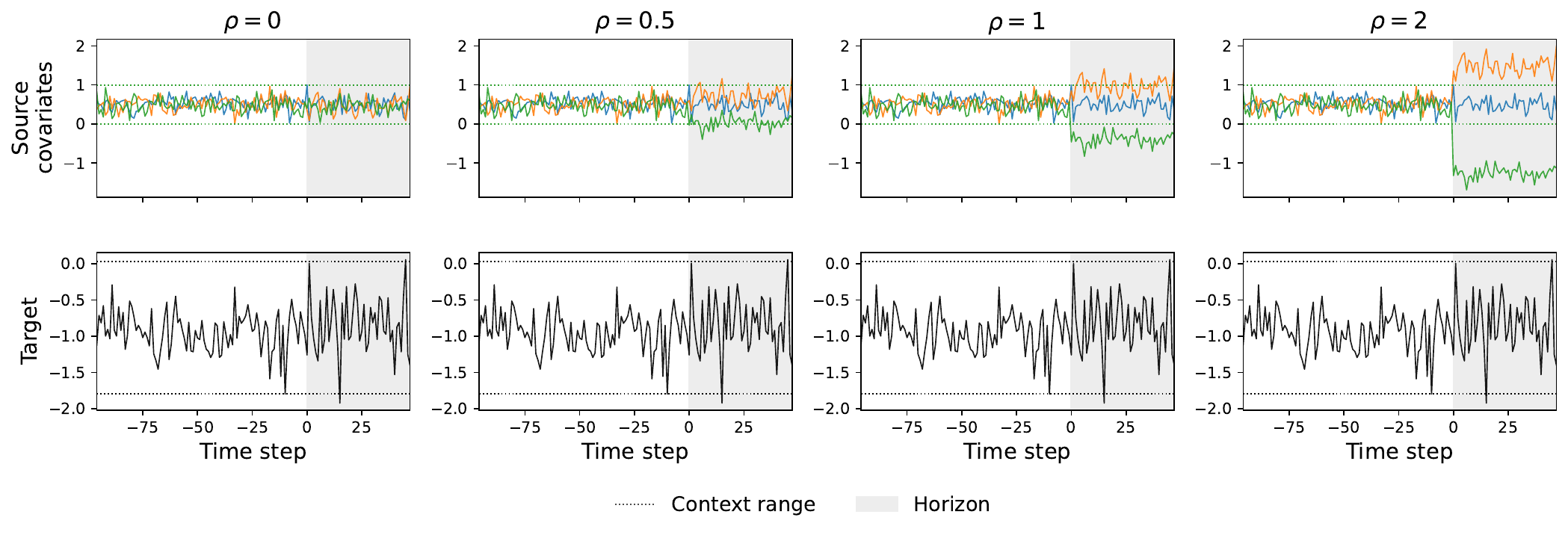}
\caption{\textbf{Distribution-shift construction on one instance.} As $\rho$ grows, the source covariates in the horizon (shaded) leave their context range (dotted), while the target is unchanged.}
\label{fig:noise_shift_example}
\end{figure}

\paragraph{Instance selection and realized shift.} One kind of instance is excluded, identically for every $\rho$ and every model: single-source relations (17 of 100 test instances), which admit no target-preserving displacement. The $\rho = 0$ point of \autoref{fig:noise-shift} is thus the contemporaneous test restricted to the remaining 83 instances. Since $\rho$ is the norm of $\Delta$ \emph{before} level-set projection, the realized per-row displacement $\lVert \tilde{c}_t - c_t \rVert$ differs from it: at $\rho = 2$ it has median $1.99$ with interquartile range $[1.82, 2.00]$. \autoref{fig:noise_shift_example} illustrates one instance across $\rho$.

\section{Lagged Noise Test Results}
\label{app:lagged-full}

\autoref{tab:lagged-full} reports the results for the lagged Noise Test, where lags are introduced through \autoref{equ:relation}: each source link independently receives a random lag $\delta_j \in \{1, \dots, \delta_{\max}\}$, so the target at time $t$ depends on covariate values up to $\delta_{\max}$ steps in the past.

Three behaviours separate the models. TabPFN-TS-3 and TS-ICL fall to the covariate-blind floor at $\delta_{\max} = 1$ and stay there for the rest of the sweep. The performance of Chronos-2 and TiRex-2 decays with the lag. Moirai-1 is flat throughout, and slightly above the covariate-blind floor everywhere.

\begin{table}[t]
\centering
\caption{\textbf{Lagged Noise Test Results.} Realized lags are drawn uniformly from $\{1, \dots, \delta_{\max}\}$, giving mean lags of $0$, $1.0$, $2.6$, $9.0$, $17.4$ and $34.2$ across the columns.}
\label{tab:lagged-full}
\begin{tabular}{l S[table-format=1.3] S[table-format=1.3] S[table-format=1.3] S[table-format=1.3] S[table-format=1.3] S[table-format=1.3]}
\toprule
& \multicolumn{6}{c}{gmean relMAE at max lag $\delta_{\max}$ $\downarrow$} \\
\cmidrule(lr){2-7}
Model (config) & {0} & {1} & {4} & {16} & {32} & {64} \\
\midrule
TabPFN-TS-3 (w/o derived features) & 0.007 & 1.002 & 1.001 & 1.000 & 1.001 & 1.002 \\
TabPFN-TS-3 (w/ RunningIndex) & 0.007 & 1.002 & 1.001 & 1.002 & 1.004 & 0.992 \\
Chronos-2 & 0.161 & 0.478 & 0.497 & 0.597 & 0.789 & 0.872 \\
TiRex-2 & 0.340 & 0.619 & 0.726 & 0.824 & 0.904 & 0.943 \\
TS-ICL (forecast) & 0.881 & 0.999 & 0.998 & 1.002 & 1.002 & 0.993 \\
TS-ICL (impute) & 0.875 & 1.000 & 0.998 & 1.001 & 1.002 & 0.992 \\
Moirai-1 (large) & 1.017 & 1.014 & 1.020 & 1.012 & 1.015 & 1.012 \\
\bottomrule
\end{tabular}
\end{table}

\section{Full X-mind Preemption Results}
\label{app:xmind-preemption}

\begin{figure}[ht!]
    \centering
    \includegraphics[width=\linewidth]{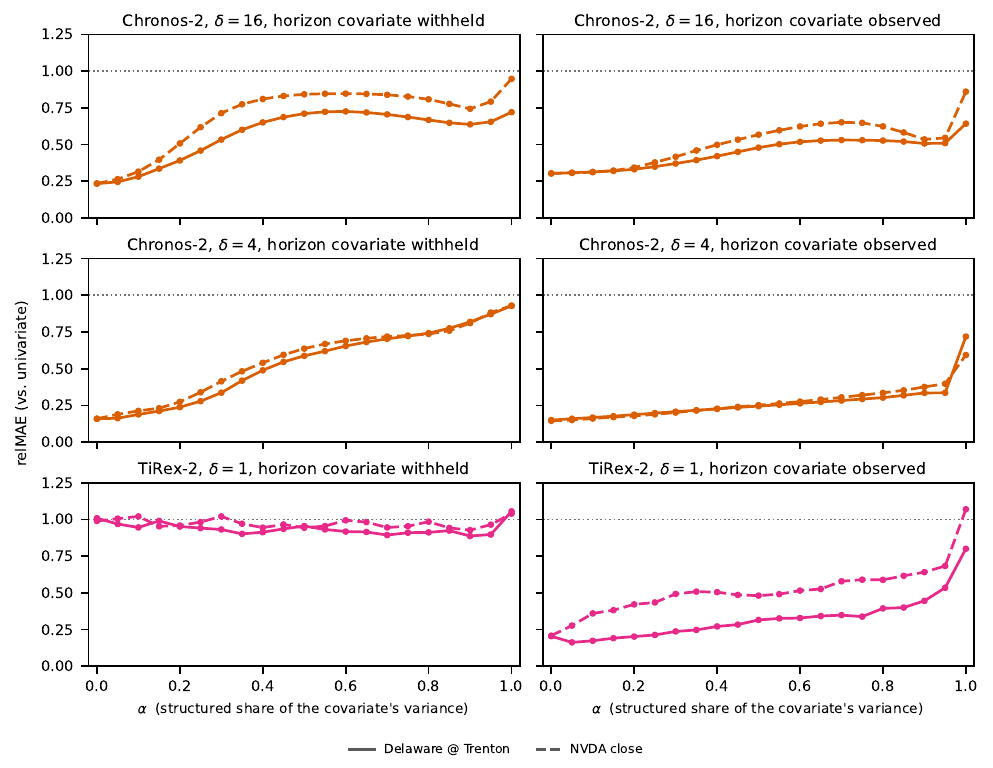}
    \caption{\textbf{Full X-mind preemption results.} Rows are a model at a lag, columns are the view of the covariate over the horizon; the construction is that of \autoref{fig:xmind_preemption}. Each panel plots relMAE against the same model's univariate forecast, as a geometric mean over $100$ instances, for both source series. Chronos-2 deteriorates in all four of its panels. TiRex-2 deteriorates when the horizon covariate is observed and is pinned at the covariate-blind floor when it is withheld.}
    \label{fig:xmind_appendix}
\end{figure}

\autoref{fig:xmind_appendix} reports in full the X-mind preemption results of \autoref{fig:xmind_preemption}. In particular, it shows why TiRex-2 is provided the horizon covariate in \autoref{fig:xmind_preemption}: with the horizon covariate withheld, TiRex-2 sits at the covariate-blind floor across the entire sweep, including at $\alpha = 0$. Withholding the horizon covariate is therefore not a protocol TiRex-2 can be measured in.

\section{Nowcasting and Related Tasks}
\label{app:nowcasting-related}

The \emph{Nowcasting} task proposed in \autoref{sec:nowcasting-def} is, in input--output terms, a sequence-to-sequence regression problem: it maps the covariates over the current context, together with a reference context in which target and covariates are observed jointly, to the target's trajectory over the current context. Its defining feature is that the target has no history on the current time axis, so it is recovered from the covariates at the same timesteps, with the relation learned in context from the reference context, rather than forecast from its own past. So framed, it differs from covariate-informed forecasting as discussed in \autoref{sec:nowcasting-def}, and is also related to but distinct from several other established tasks, as elaborated below.

\paragraph{Nowcasting vs.\ economics and weather nowcasting.}
Our use of the term nowcasting is related to but also differs from both prior senses. In macroeconomics, nowcasting estimates the current value of a publication-delayed target (e.g., quarterly GDP) from timelier mixed-frequency indicators \citep{giannone_nowcasting_2007}: the target's own history runs right up to the ragged edge, whereas in our setting the target is missing over the entire current context, observed only in a disjoint reference context. In meteorology, nowcasting forecasts local fields over horizons of $0$ to $6$ hours by extrapolating their own past \citep{browning1982nowcasting}: despite the name, it is actually short-horizon forecasting. We repurpose the term \textit{\textbf{now}}casting to contrast the task with covariate-informed \textit{\textbf{fore}}casting, which it structurally resembles. Rather than being projected forward from its own immediate history, the target is inferred from the covariates at the same timesteps, hence the ``now''.

\paragraph{Nowcasting vs.\ multimodal virtual sensing (\textsc{MuViS}).}
Our setting is closest to \textsc{MuViS} \citep{brandt2026muvis} in structure, a context window regressed onto an unobserved, sensor-like target, but is strictly more general. \textsc{MuViS} presupposes ``a physically grounded, sensor-based data-generating process'', is trained end-to-end per configuration, and targets a single value at $t_0$, whereas our formulation is domain-agnostic, training-free at deployment, and regresses onto the full target trajectory, conditioning in-context \citep{brown_language_2020} on a disjoint reference context rather than being fit per configuration. \textsc{MuViS} is thus a point-valued, sensing-specific, supervised instance of the proposed setting.

\paragraph{Nowcasting vs.\ time-series extrinsic regression (TSER).}
TSER predicts a single continuous value from a univariate or multivariate series, where the target may lie outside the input and need not be a future value or depend on recent observations \citep{Tan2020MonashUU}; a future target reduces the problem to forecasting, and a discrete one to classification. Our setting shares TSER's defining \emph{extrinsic} property, namely that the target is not a continuation of the input, but departs from it on two structural counts. First, output cardinality: TSER regresses onto a scalar, whereas we regress onto a trajectory, making the task sequence-to-sequence rather than sequence-to-value. Second, nowcasting conditions on a disjoint context comprising both covariate and target channels, whereas TSER conditions only on the input series; this admits a zero-shot, cross-variate regime that standard TSER does not.

\section{Nowcasting Datasets and Test Cases}
\label{app:nowcasting-datasets}

\paragraph{Revs.} We use the Revs Program Vehicle Dynamics Database~\citep{kegelman2017insights}, telemetry from instrumented vintage race cars recorded during three live events: the 2013 Targa Sixty-Six at Palm Beach International Raceway and the 2013 Monterey Motorsports Reunion at Laguna Seca, both with a 1963 Chevrolet Corvette Grand Sport, and the 2014 Targa Sixty-Six with a 1965 Ferrari 250 LM. For this database, we reuse the preprocessing of \textsc{MuViS}~\citep{brandt2026muvis}. Each outing is resampled to $20$\,Hz by keeping the first sample in every $50$\,ms bin, four outings are excluded as in \textsc{MuViS}, and only contiguous intervals with longitudinal velocity $v_x \ge 3$\,m/s are retained. This follows \citet{brandt2025from}, who find low-speed data (below $1$\,m/s) to be unreliable: when $v_x$ is small, measurement noise in $v_y$ dominates, and the relations between $v_y$ and the other channels no longer hold stably. The stricter threshold additionally removes the stop-and-go phases at the start of an outing. We deviate from \textsc{MuViS} in three respects. First, each retained interval is kept whole as one recording instead of being cut into short windows, since nowcasting needs long contexts. Second, intervals shorter than $1500$ steps ($75$\,s) are discarded, so that every recording can supply a $1200$-step reference context with headroom; this keeps $94.7\%$ of the samples with $v_x \ge 3$\,m/s. Third, we retain eight channels, inspired by lateral velocity estimation, a canonical vehicle state estimation task: longitudinal/lateral velocity, longitudinal/lateral acceleration, and yaw rate form the state set that kinematic observers solve from exactly this combination~\citep{558920}, and we add handwheel angle, throttle, and brake as the driver inputs that causally excite them. This yields one recording per outing, 18 in total, of $4942$ to $28544$ steps. The Revs test case in \autoref{tab:nowcast-relmae} uses three of them, one per event (recordings of $9833$, $27359$, and $10321$ steps): each serves in turn as the current recording, with reference contexts drawn from the other two, so reference and current contexts always come from different outings and across events, possibly from different cars. A variant using all eighteen recordings, in which each serves in turn as the current recording with reference contexts drawn from the other seventeen, is reported in \autoref{app:revs-all}; it is uniformly harder but leaves every conclusion of \autoref{tab:nowcast-relmae} intact.

\paragraph{Jena.} We use the Jena climate record~\citep{jena_climate}, measured at the weather station of the Max Planck Institute for Biogeochemistry in Jena, Germany, at $10$-minute resolution from 2009 to 2016. We cut three one-month recordings from it, each running from 00:00 on the 20th of one month to 00:00 on the 20th of the next ($4465$ steps): July to August 2011 (summer 2011), July to August 2012 (summer 2012), and January to February 2012 (winter 2012). All three recordings are gap-free. We drop the three wind channels (speed, maximum speed, and direction) and keep the eleven thermodynamic channels, namely pressure, temperature, potential temperature, dew point, relative humidity, the saturation, actual, and deficit vapor pressures, specific humidity, water-vapor concentration, and air density, which are tied to one another through thermodynamic relations. The summer$\leftrightarrow$summer case pairs summer 2011 with summer 2012 and the winter$\leftrightarrow$summer case pairs winter 2012 with summer 2012. Within each pair, each recording serves in turn as the current context recording, with its reference contexts drawn from the other one. In the winter$\leftrightarrow$summer case, the temperature ranges of the two recordings barely overlap ($-21.0$ to $7.9\,^{\circ}$C in winter 2012, $7.5$ to $35.6\,^{\circ}$C in summer 2012), while the same thermodynamic relations hold among the channels.

\paragraph{Beijing.} We start from the BeijingPM25Quality reformulation~\citep{Tan2020MonashUU} of the Beijing Multi-Site Air-Quality data~\citep{zhang2017cautionary}, preprocessed as in \textsc{MuViS}~\citep{brandt2026muvis}: each instance covers one day at one of 12 monitoring sites, with 24 hourly values of nine channels (SO$_2$, NO$_2$, CO, O$_3$, temperature, pressure, dew point, rainfall, and wind speed) and a PM2.5 label, and missing hourly values are linearly interpolated within each instance. We average each instance over its 24 hours and append the PM2.5 label as a tenth channel, giving one 10-channel observation per site and day. Grouping these observations by site and ordering them by date yields one daily series per site, which we reindex onto a uniform daily grid; the days absent from the archive ($4.1\%$ of site-days in the training split, in gaps of up to 62 days, and $1.0\%$ in the test split) are filled by linear interpolation in time. This results in 12 gap-free series per split, spanning 1036 days (2013-03-01 to 2015-12-31) in the training split and 425 days (2016-01-01 to 2017-02-28) in the test split. The test-split series serve as current context recordings, and each reference context is an entire training-split series drawn at random, which therefore predates the window of interest and may come from a different site.

\section{NaN-Delimiter Length Ablation}
\label{app:nan-ablation}

The delimiter length used throughout \autoref{sec:nowcasting} is fixed at $L = 64$ without justification. We therefore sweep it ($L \in \{0, 1, 4, 8, 12, 16, 32, 64, 72, 128, 256\}$) for Chronos-2 on the nowcasting task, holding almost everything at the configuration of \autoref{sec:nowcasting-results}: the same four test cases, and the same metric (relMAE), baseline and aggregation. We restrict the sweep to the open-weight model on purpose: the continued-pretrained checkpoints of \autoref{sec:training} were trained with a $64$-step NaN delimiter, so varying $L$ for them would confound delimiter length with a train--test mismatch.

\begin{figure}[t]
    \centering
    \includegraphics[width=\linewidth]{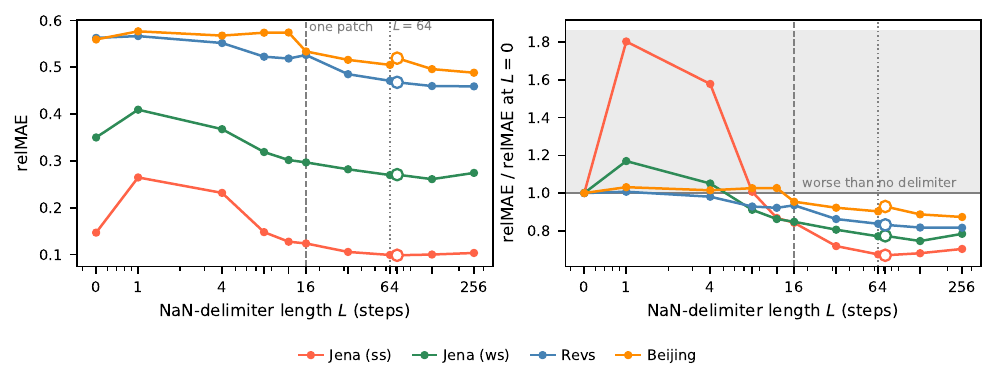}
    \caption{\textbf{NaN-delimiter length ablation} (Chronos-2 zero-shot, retrieval seed 42). \textbf{Left:} relMAE against the delimiter length $L$. The $L = 0$ and $L = 64$ points correspond to the seed-42 runs of the two Chronos-2 rows of \autoref{tab:nowcast-relmae}. \textbf{Right:} the same curves normalized by each case's own $L = 0$, which makes the four cases comparable despite their differing absolute levels; the shaded region is where the delimiter is worse than inserting nothing. Dashed line: one Chronos-2 input patch ($16$ steps). Dotted line: the $L = 64$ used throughout the paper. Hollow markers: $L = 72$, deliberately chosen to be misaligned with the patch grid.}
    \label{fig:nan_ablation}
\end{figure}

\autoref{fig:nan_ablation} shows that the delimiter has a threshold, and that below it the cue is actively harmful. A one-step delimiter is \emph{worse than no delimiter at all} on all four cases, by as much as $80\%$ on same-season Jena ($0.147 \rightarrow 0.265$), and a four-step delimiter is still worse on three of the four. The natural reading is that a short run of NaNs is treated as missing data to be imputed, so the model bridges it and continues to read the two contexts as one series, which is worse than presenting an honest seam. The crossover to a net benefit lies between $L = 8$ and $L = 16$, and it is gradual rather than a step.

Above $L = 32$ the exact value is immaterial: from there onward every case is flat to within a few percent and the remaining variation has no consistent direction. We therefore keep $L = 64$ throughout the paper as a safe interior choice, and note that the practical guidance from this ablation is a lower bound rather than a tuned value: any delimiter of a few tens of steps will do, but a very short one is worse than none.

Furthermore, the performance of $L = 72$, i.e., $4.5$ patches, remains within a few percent ($-1\%$ to $+4\%$) of its aligned neighbour ($L = 64$, i.e., $4$ patches) across all cases. This indicates that what matters is the \emph{length} of the delimiter, not its alignment with the model's patch grid.

\section{Continued Pre-training Details}
\label{app:cpt-details}

\paragraph{Data.} We generate separate KernelSynth~\citep{ansari2024chronos} pools for training and validation using \texttt{n\_samples=16384} and \texttt{n\_samples=2048}, respectively; each run generates three univariate series of length $1328$ per requested sample, and consecutive CSV columns are grouped in triplets to form the base three-variate series. Each univariate series is sampled from a Gaussian-process prior with a kernel formed by randomly combining, via sums and products, up to five kernels drawn with replacement from KernelSynth's kernel bank. The base channels are multivariatised into $11$ channels per series with contemporaneous relations only, and consecutive series are paired as described in \autoref{sec:cpt-recipe}. Each pair yields two instances, in which the two members take turns as the reference: the reference member's first $1200$ steps, a $64$-step NaN delimiter, and the other member's last $64$ steps, stitched into a $1328$-step recording in which one randomly chosen channel is the target and the other $10$ are covariates known over the full span. The training set comprises $16{,}384$ instances ($8{,}192$ pairs) and the validation set $2{,}048$ instances ($1{,}024$ pairs). The loss is the pinball loss over Chronos-2's $21$ quantile levels on the target's last $64$ steps.

\paragraph{Training.} We use the fine-tuning pipeline of the Chronos-2 codebase (chronos-forecasting~2.2.2) with two modifications. First, the stock pipeline samples a random forecast cut point within each series, which would break the reference--delimiter--current structure; we fix the cut point to the last $64$ steps, so every instance is seen exactly as constructed. Second, all parameters outside the $12$ group-attention layers are frozen. Hyperparameters were not tuned and are listed in \autoref{tab:cpt-hparams}. Batch size in the Chronos-2 pipeline counts channel rows and is filled with whole instances until it reaches at least 128 rows, so each batch holds $12$ instances (132 rows), drawn uniformly with replacement. The model is validated every $100$ steps and the checkpoint with the lowest validation loss is kept: it is reached at step $4{,}400$ (validation loss $1.367$, from $1.620$ at step $100$ and $1.391$ at step $10{,}000$), after about $52{,}800$ instances, or $3.2$ passes over the training set. Training takes $2.6$\,h on a single NVIDIA L4 GPU, including validation. A rerun with the same configuration reproduces the checkpoint bit for bit.

\begin{table}[ht]
\centering
\small
\caption{Continued pre-training hyperparameters.}
\label{tab:cpt-hparams}
\begin{tabular}{ll}
\toprule
Initialization & Chronos-2 open weights (revision \texttt{0f8a440}) \\
Trainable parameters & group attention only, $28.3$M of $119.5$M \\
Optimizer & AdamW ($\beta_1 = 0.9$, $\beta_2 = 0.999$, $\epsilon = 10^{-8}$), weight decay $0$ \\
Learning rate & $10^{-5}$, linear decay to $0$, no warmup \\
Gradient clipping & global norm $1.0$ \\
Batch size & $\geq$128 channel rows, filled with whole instances (12 instances, 132 rows) \\
Training steps & $10{,}000$; checkpoint selected by validation loss (step $4{,}400$) \\
Validation & every $100$ steps on $2{,}048$ instances \\
Context length & $8192$ (the full $1264$-step context is always visible) \\
Prediction length & $64$ \\
Dropout & $0.1$ (as pre-trained) \\
Precision & bfloat16 mixed precision with TF32 \\
Seed & $42$ \\
Hardware & $1\times$ NVIDIA L4, $2.6$\,h \\
\bottomrule
\end{tabular}
\end{table}

\paragraph{Distillation.} The variants marked ``distillation'' in \autoref{tab:nowcast-relmae} and \autoref{fig:fevbench} add a distillation term, the standard continual-learning remedy for catastrophic forgetting, which we include to test it against the structural remedy of restricting the update to the group-attention parameters. Distillation doubles the training set: alongside the 16{,}384 Nowcasting instances it adds 16{,}384 ordinary forecasting instances built from the same synthetic data. Each takes the reference member of a pair, keeps the same target channel, and retains its first 1{,}264 steps with the covariates observed only in the past and no NaN delimiter, so that the final 64 steps form a conventional forecast horizon adjacent to its context. The targets for these instances are \textit{not} the ground truth but the predictions of the teacher: before training, the frozen open-weights Chronos-2 predicts all 21 quantile levels of those 64 steps from the preceding 1{,}200, and the predictions are cached. On such rows the pinball loss is replaced by the mean squared error between the student's and the teacher's quantiles in the context-normalized space, scaled by the fraction of distillation rows in the batch; Nowcasting rows keep the pinball loss described above. All variants start from the same open-weights checkpoint, see the same Nowcasting instances, use the hyperparameters of \autoref{tab:cpt-hparams}, and are validated identically on the same 2{,}048 held-out Nowcasting instances, with the lowest-validation-loss checkpoint retained.

\section{The Revs-all Variant}
\label{app:revs-all}

The Revs test case of \autoref{tab:nowcast-relmae} uses three of the eighteen recordings, one per event, as described in \autoref{app:nowcasting-datasets}. To check the robustness of our observations, we repeat it with all eighteen: each recording serves in turn as the current recording, with its reference contexts drawn from the other seventeen, so pairings now span cars and events far more widely. The cost is the reason this is a check rather than the main protocol: Revs-all scores $127{,}136$ target windows against $14{,}664$, roughly nine times the inference per model. We therefore run it at a single seed ($42$), and omit Moirai-1 (large), which is both the slowest model in our suite and the one for which the evidence of the lack of a capable Y-mind is already overwhelming.

\begin{table}[ht]
\centering
\small
\caption{\textbf{Revs with three recordings and with all eighteen.} Geometric-mean relMAE and relWQL, seed $42$ for both variants, with the degenerate \texttt{brake} channel excluded as elsewhere. Both columns are single-seed, so the left pair differs marginally from \autoref{tab:nowcast-relmae}, which averages Revs over three seeds. $L$ is the NaN-delimiter length.}
\label{tab:revs-all}
\begin{tabular}{l c *{4}{S[table-format=1.3]}}
\toprule
 & & \multicolumn{2}{c}{Revs (3 recordings)} & \multicolumn{2}{c}{Revs-all (18 recordings)} \\
\cmidrule(lr){3-4} \cmidrule(lr){5-6}
 & {$L$} & {relMAE} & {relWQL} & {relMAE} & {relWQL} \\
\midrule
\multirow{2}{*}{Chronos-2} & 0 & 0.563 & 0.494 & 0.610 & 0.521 \\
 & 64 & 0.471 & 0.410 & 0.514 & 0.436 \\
\midrule
Chronos-2 (CPT, targeted) & 64 & \bfseries 0.439 & \bfseries 0.389 & \bfseries 0.468 & \bfseries 0.406 \\
Chronos-2 (CPT, targeted + distill) & 64 & 0.445 & 0.392 & 0.480 & 0.415 \\
\midrule
\multirow{2}{*}{TS-ICL (forecast)} & 0 & 0.896 & 0.825 & 0.948 & 0.857 \\
 & 64 & 0.996 & 0.938 & 1.016 & 0.937 \\
\midrule
\multirow{2}{*}{TS-ICL (impute)} & 0 & 1.184 & 1.068 & 1.238 & 1.092 \\
 & 64 & 0.995 & 0.893 & 1.054 & 0.928 \\
\midrule
\makecell[l]{TabPFN-TS-3\\(w/o derived features)} & 0 & 0.459 & 0.405 & 0.505 & 0.434 \\
\midrule
\multirow{2}{*}{TiRex-2} & 0 & 0.562 & 0.497 & 0.603 & 0.521 \\
 & 64 & 0.508 & 0.443 & 0.548 & 0.467 \\
\bottomrule
\end{tabular}
\end{table}

No conclusion in \autoref{tab:nowcast-relmae} changes, although every model is worse on the larger variant, by $2.1\%$ to $10.0\%$ in relMAE, which is what one expects when reference and current contexts are drawn from a more heterogeneous pool of outings.

\section{Full fev-bench Results}
\label{app:fevbench-full}

\begin{figure}[ht]
  \centering
  \includegraphics[width=\textwidth]{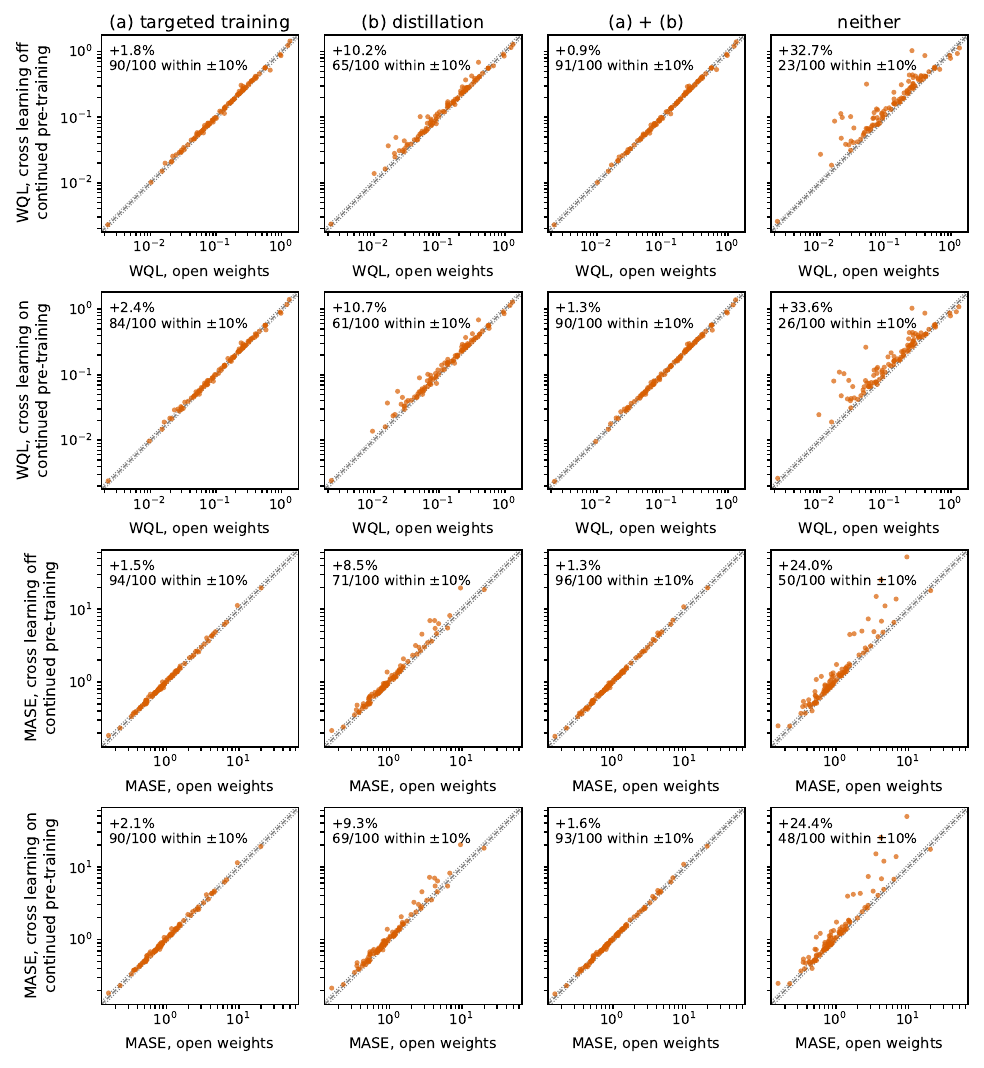}
  \caption{\textbf{Fev-bench results after continued pre-training}, for all metric and cross-learning combinations. Columns are the four variants of \autoref{fig:fevbench}; rows are WQL and MASE, each with cross learning off and on. Each point is one of the 100 tasks, comparing its error under the variant ($y$) to that under the Chronos-2 open weights ($x$). Points above the dashed diagonal are tasks where the variant is worse, and the dotted lines mark $\pm 10\%$. Each panel reports the change in geometric-mean error and how many tasks stay within $\pm 10\%$. Axes are shared within each metric.}
  \label{fig:fevbench-full}
\end{figure}

\autoref{fig:fevbench-full} extends \autoref{fig:fevbench} to both of fev-bench's headline metrics, WQL and MASE, and to both cross-learning settings. Cross learning toggles whether Chronos-2 shares information across all series in an inference batch, rather than only among the variates of each series~\citep{ansari2025chronos2}. The four variants rank the same way in all four settings. Toggling cross learning changes each variant's aggregate by less than one percentage point, so the main-text setting (cross learning off) is representative.

\end{document}